\pdfoutput=1
\documentclass[a4paper,fleqn]{cas-sc}

\usepackage[authoryear,longnamesfirst]{natbib}
\usepackage{amssymb,bm}
\usepackage{enumitem}
\usepackage{colortbl}
\definecolor{oursbg}{RGB}{222,235,247}
\definecolor{qbg}{RGB}{253,241,226}
\definecolor{qframe}{RGB}{215,215,215}
\newcounter{qpart}
\newcommand{\qpart}[1]{\par\addvspace{10pt}\stepcounter{qpart}%
  \noindent{\setlength{\fboxsep}{4pt}\fcolorbox{qframe}{qbg}{\parbox{\dimexpr\linewidth-2\fboxsep-2\fboxrule\relax}{\hspace{0.6em}\rmfamily\bfseries (\arabic{qpart})\ #1}}}%
  \par\nobreak\vspace{5pt}\noindent\ignorespaces}

\usepackage{algorithm}
\usepackage{algpseudocode}
\usepackage{microtype}
\usepackage{adjustbox}
\hypersetup{hidelinks}
\ExplSyntaxOn
\bool_gset_true:N \g_stm_nologo_bool
\ExplSyntaxOff

\newcommand{\method}{\textup{GKNO}}
\newcommand{\R}{\mathbb{R}}
\newcommand{\C}{\mathbb{C}}
\newcommand{\Sph}{\mathbb{S}^1}
\newcommand{\pairs}{\mathcal{P}}
\DeclareMathOperator{\LN}{LN}
\DeclareMathOperator{\MHA}{MHA}
\DeclareMathOperator{\GELU}{GELU}
\newtheorem{proposition}{Proposition}
\newproof{pf}{Proof}
\begin{document}

\shorttitle{Propagation Physics in Neural Operators for Sound Localization Across Arrays}
\shortauthors{M. Wang et al.}

\title[mode=title]{Embedding Propagation Physics in Neural Operators for Multi-Source Sound Localization Across Microphone Arrays}

\author[1]{Mingchen Wang}
\fnmark[1]
\ead{mingchenw99@gmail.com}

\author[2]{Bo Zhang}
\fnmark[1]
\ead{241090500116@stu.haut.edu.cn}

\author[3]{Zhiyuan Fu}
\fnmark[1]
\ead{fuzhiyuan26@mails.ucas.ac.cn}

\author[4]{Shuo Zhang}
\cormark[1]
\ead{shuo.zhang@ttu.edu}

\affiliation[1]{organization={College of Intelligent Equipment, Shandong University of Science and Technology},
                city={Taian},
                postcode={271000},
                state={Shandong},
                country={China}}
\affiliation[2]{organization={College of Electrical Engineering, Henan University of Technology},
                city={Zhengzhou},
                postcode={450001},
                country={China}}
\affiliation[3]{organization={College of Resources and Environment, University of Chinese Academy of Sciences},
                city={Beijing},
                postcode={100049},
                country={China}}
\affiliation[4]{organization={Department of Mathematics and Statistics, Texas Tech University},
                city={Lubbock},
                state={TX},
                postcode={79409},
                country={USA}}

\fntext[fn1]{These authors contributed equally to this work.}
\cortext[cor1]{Corresponding author}

\begin{abstract}
Learned direction-of-arrival (DOA) estimators are accurate in reverberant rooms, but most are trained for a single microphone array and must be retrained whenever the array changes. Yet the array geometry is known at inference time and gives the propagation delays in closed form. We ask: \emph{can known propagation physics make one learned localizer work on arrays it has never seen?} We formulate multi-source DOA estimation as operator learning from the recording and the microphone coordinates to a direction field on the azimuth circle. The proposed Geometry-Kernel Neural Operator (GKNO) places the physics in a parameter-free steering kernel that phase-aligns every microphone pair to a query direction, and learns only how to aggregate the aligned features over pairs, time frames, and directions. The model accepts any number of microphones, is equivariant to array rotation, and can output directions at any angular resolution. We compare it with eight learned and six classical baselines on simulated reverberant scenes with one or two talkers, with the number of sources given. Evaluated on a $1^\circ$ grid of directions, GKNO (0.91M parameters) achieves state-of-the-art performance, with a mean absolute error of $2.78^\circ$ and a median error of $1.03^\circ$. It generalizes well to array geometries not seen in training and, without fine-tuning, to real recordings with one talker and with mixtures of two recorded talkers. Code: \url{https://github.com/ShuoZHANG-BOT/GKNO}.
\end{abstract}


\maketitle

\section{Introduction}
\label{sec:intro}

Sound source localization (SSL) estimates the directions of arrival (DOAs) of active talkers and serves as a front end for speech enhancement, speaker diarization, robot audition, and smart-glasses interfaces~\citep{brandstein2001microphone,grumiaux2022survey}. The microphone arrays of these devices differ widely: the number of microphones, their spacing, and their layout change from one product to the next. A localizer that has to be retrained for every array is therefore costly to deploy.

Existing estimators meet this requirement only in part. \emph{Classical estimators}, such as GCC-PHAT, SRP-PHAT, and subspace methods~\citep{knapp1976gcc,dibiase2000srp,schmidt1986music}, are derived from the propagation model and need only the microphone coordinates, so they apply to any array. However, their accuracy drops quickly under reverberation and with several talkers, particularly for small apertures. \emph{Learned estimators} are far more robust in these conditions~\citep{chakrabarty2019multi,adavanne2019seld,yang2022srpdnn,wang2024ipdnet,grinstein2024neuralsrp,diazguerra2021cross3d}, but most of them are tied to the array they were trained on: the input layer fixes the number and the order of the channels, and the network learns phase patterns that are specific to one geometry.

Recent array-agnostic methods remove this restriction in one of two ways. The first predicts the direct-path phase difference of each microphone pair~\citep{yang2022srpdnn,wang2024ipdnet} and then finds the directions with a search that is not trained. The second pools pair features with set networks~\citep{zaheer2017deepsets,lee2019settransformer} and has to learn from data how phase and geometry determine direction. In both cases the geometry stays outside the learned model, although it is cheap information: the microphone coordinates are known at inference time, and the far-field delay of any pair for any candidate direction follows from them in closed form. This raises a central question: \emph{can known propagation physics make one learned localizer work on arrays it has never seen?}

We answer this question with operator learning. Neural operators learn maps between functions and do not depend on how the functions are sampled~\citep{kovachki2023neuraloperator,li2021fno,lu2021deeponet}. Array-agnostic localization has this structure on both sides. On the input side, the microphones are sample points of the sound field, and their number and positions vary across devices. On the output side, the result is a direction field $\ell:\Sph\to\R$ that can be evaluated at any resolution. Moreover, SRP-PHAT is already an operator of this kind: it integrates the cross-spectra of all microphone pairs against a steering kernel fixed by the geometry, i.e., it is a linear kernel integral operator, which is exactly why it applies to every array. In operator learning for partial differential equations, known physics usually enters through the loss or through pretraining~\citep{wang2021pideeponet,li2024pino,zhang2026cheapphysics}. Here the physics holds exactly and in closed form for every array, so it can be built into the architecture as the kernel.

Building such an operator raises three difficulties: raw inter-channel phases are not comparable across arrays, the number of pairs varies with the array, and with several talkers the field must keep close sources apart. Our \emph{Geometry-Kernel Neural Operator} (\method{}; Fig.~\ref{fig:overview}) addresses each of them. First, a parameter-free steering kernel phase-aligns every microphone pair to a query direction, so that all learned components act on features that are comparable across arrays. Second, a kernel integral over the set of pairs, with attention across pairs, handles arrays of any size. Third, a direction-conditioned pooling of the time frames, followed by Fourier layers on the azimuth circle and trained with a narrow target, produces the field and keeps close sources apart. As a result, \method{} accepts any number of microphones, does not depend on the order of the microphone pairs, is equivariant to array rotation (exactly when the query grid rotates with the array, and on a fixed grid for rotations by multiples of its spacing), and can be queried at any angular resolution (Prop.~\ref{prop:props}).

We evaluate a single trained \method{} against eight learned and six classical baselines, on one in-distribution and nine unseen array geometries and on real recordings. The conditions under which the model is less accurate, its behaviour on real recordings, and its cost are discussed in Section~\ref{sec:discussion}.

Our contributions are threefold:
\begin{enumerate}[leftmargin=*,nosep]
\item \textbf{Operator formulation with a physical kernel.} We formulate array-agnostic multi-source DOA estimation as learning an operator from the signals and the microphone coordinates to a direction field on $\Sph$. The propagation physics is placed in a parameter-free steering kernel, which is the only path through which the coordinates act on the signals and which makes the features of different arrays comparable (Sec.~\ref{sec:gkno}).
\item \textbf{Geometry-Kernel Neural Operator.} We propose \method{}, which learns only the aggregation of the phase-aligned features: attention over the set of microphone pairs, direction-conditioned weighting of the time frames, and Fourier layers on the azimuth circle trained with a narrow target. By construction, the model accepts any number of microphones, is equivariant to array rotation, and can output directions at any angular resolution (Prop.~\ref{prop:props}).
\item \textbf{Experimental results.} Among 15 methods, a single \method{} with 0.91M parameters achieves state-of-the-art performance, with a mean absolute error of $2.78^\circ$ and a median error of $1.03^\circ$ (at $Q{=}360$, with the number of sources given). It generalizes well to unseen array geometries and, without fine-tuning, to real recordings. The same model also handles signals from $0.25$ to $4$\,s, arrays with up to 16 microphones, and three simultaneous sources, although it was trained with one or two (Secs.~\ref{sec:results}--\ref{sec:res-ablation}).
\end{enumerate}
The proof of Proposition~\ref{prop:props}, additional results, and experimental details are in Appendices~\ref{app:proof}, \ref{app:additional-results}, and~\ref{app:experimental_details}.

\section{Related Work}
\label{sec:related}

\paragraph{Learned and array-agnostic localization.}
Early learned localizers map spectral or correlation features of one fixed array to a grid of directions with feed-forward, convolutional, or recurrent networks~\citep{xiao2015learning,he2018deep,chakrabarty2019multi,adavanne2019seld,perotin2019crnn}; \citet{grumiaux2022survey} give a survey. Later CNNs process SRP maps on 3D or spherical grids~\citep{diazguerra2021cross3d,diazguerra2023icodoa}, and Neural-SRP learns the steered response directly~\citep{grinstein2024neuralsrp}. SRP-DNN and IPDnet~\citep{yang2022srpdnn,wang2024ipdnet} regress direct-path inter-channel phase differences per pair, which makes the network itself geometry-independent; IPDnet builds on the full-band and narrow-band network of FN-SSL~\citep{wang2023fnssl}. For separation and enhancement, networks accept arbitrary microphone sets through permutation-invariant pooling across channels~\citep{luo2020tac} or training on many geometries~\citep{yoshioka2022vararray,taherian2022one}, typically without using the coordinates. Yet in localization the coordinates cannot be ignored, because the mapping from phase to direction depends on them, and pairwise methods still turn phases into directions by an untrained grid scan or iterative detection. Here \method{} also works per pair, but lets the coordinates act on the signals only through the steering kernel and learns the full pair-to-direction mapping end to end.

\paragraph{Neural operators and physics in the architecture.}
Neural operators learn discretization-independent maps between function spaces~\citep{kovachki2023neuraloperator}, including kernel integral operators on graphs~\citep{li2020gkn}, the Fourier neural operator (FNO)~\citep{li2021fno}, and DeepONet~\citep{lu2021deeponet}; permutation-invariant set functions~\citep{zaheer2017deepsets,lee2019settransformer} can be viewed as operators on point sets. For localization, discretization independence means that the learned map depends neither on the set of microphones nor on the grid of directions, so a model is array-agnostic by formulation rather than by training on many arrays. Known physics usually enters operator learning through the training loss~\citep{wang2021pideeponet,li2024pino} or physics-informed pretraining~\citep{zhang2026cheapphysics}, and invariances through equivariant design~\citep{cohen2016group,bronstein2021geometric}. Yet the framework alone is not sufficient: given the same pair features and coordinates, DeepONet, DeepSets, and the Set Transformer are about four times less accurate than \method{} (Sec.~\ref{sec:results}), because they must learn how phase and geometry determine direction. Here the kernel is given by wave propagation, a kernel integral over microphone pairs is followed by an FNO on the output circle, and SRP-PHAT is recovered as the special case in which the integral is linear and nothing is learned.

\section{Method}
\label{sec:method}

To make one localizer applicable to arbitrary planar arrays, \method{} lets the microphone coordinates act on the signals only through a parameter-free steering kernel, and all learned components operate on the resulting phase-aligned features (Fig.~\ref{fig:overview}). After stating the problem and the properties the operator should have (Sec.~\ref{sec:problem}), we describe the architecture (Sec.~\ref{sec:gkno}) and then its training and inference (Sec.~\ref{sec:training}).

\subsection{Problem Formulation}
\label{sec:problem}

Consider a planar array of $M\ge2$ microphones at known, array-centred positions
$\bm r_1,\dots,\bm r_M\in\R^2$, recording $K$ static far-field sources at azimuths
$\theta_1,\dots,\theta_K\in\Sph$ in a reverberant room, where $\Sph$ denotes the
azimuth circle, i.e., angles modulo $2\pi$. Let $X_m(f,t)\in\C$ denote the
short-time Fourier transform (STFT) of channel $m$ at frequency $f$ (in Hz) and frame
$t=1,\dots,T$. We keep $F$ frequency bins $f_1<\dots<f_F$; the STFT settings are given in
Appendix~\ref{app:setup}. We write $X=\{X_m\}_{m=1}^M$ and $\bm r=\{\bm r_m\}_{m=1}^M$ for
the sets of spectra and coordinates. We seek an operator
\begin{equation}
  \mathcal{G}:\ (X,\bm r)\ \longmapsto\ \ell(\cdot)\in L^2(\Sph),
  \label{eq:operator}
\end{equation}
whose output $\ell(\theta)$ is a direction field (a logit per direction). The
source azimuths are read from it as its $K$ dominant peaks. We assume $K$ is
known. In practice the field is evaluated on a uniform query grid
$\Theta=\{2\pi q/Q\}_{q=0}^{Q-1}$ of $Q$ directions.

A physically meaningful $\mathcal{G}$ should have the following properties.
\begin{enumerate}
  \item[(P1)] \emph{Permutation invariance:} it does not depend on the
        order in which the microphones are listed.
  \item[(P2)] \emph{Variable cardinality:} it accepts any $M\ge2$.
  \item[(P3)] \emph{Rotation equivariance:} rotating the array by an angle $\phi$
        shifts the field by $\phi$, i.e.,
        $\mathcal{G}(X,\bm R_\phi\bm r)(\theta+\phi)=\mathcal{G}(X,\bm r)(\theta)$,
        where $\bm R_\phi\in\R^{2\times2}$ is the rotation matrix applied to every
        coordinate.
  \item[(P4)] \emph{Resolution freedom:} the field can be evaluated on a
        uniform grid of any size $Q$, independently of the grid used in training.
\end{enumerate}
Grid classifiers with a fixed channel input satisfy none of these.
Section~\ref{sec:gkno} constructs an operator that satisfies (P2)--(P4) by
design. (P1) is satisfied only approximately: the operator is exactly invariant to the
order of the microphone \emph{pairs}, but every relabeling of the microphones other than the
identity also reverses some pairs, and invariance to this reversal is learned rather than built in
(Proposition~\ref{prop:props}).

\subsection{GKNO Architecture}
\label{sec:gkno}

\begin{figure}[pos=htbp]
\centering
\includegraphics[width=\textwidth]{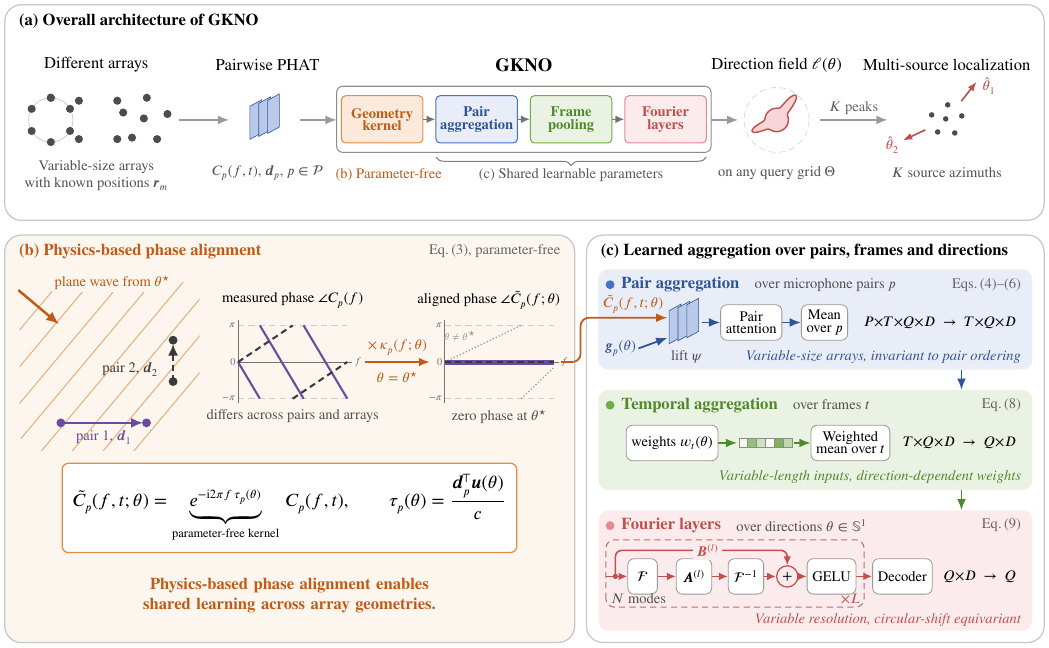}
\caption{Overview of GKNO. (a) The model maps the recording and the microphone coordinates of an arbitrary array to a direction field on the azimuth circle, whose peaks give the source directions. (b) The parameter-free geometry kernel removes the direction-dependent delay of each microphone pair, so that the pair phases become flat at the true direction $\theta^\star$. (c) Learned components with shared weights aggregate the aligned features over pairs, frames, and directions.}
\label{fig:overview}
\end{figure}

\method{} realizes Eq.~\eqref{eq:operator} with a pairwise phase transform as preprocessing, followed by the four stages of Fig.~\ref{fig:overview}: the physical geometry kernel, a learned kernel integral over microphone pairs, a direction-conditioned aggregation of time frames, and a Fourier neural operator on the azimuth circle.

\subsubsection{Pairwise Phase Transform}
Let $\pairs=\{(i,j):1\le i<j\le M\}$ be the set of microphone pairs, with
$|\pairs|=P=M(M-1)/2$. For every pair $p=(i,j)\in\pairs$ we compute the cross-spectrum
normalized by the phase transform (PHAT) and the baseline vector
\begin{equation}
  C_p(f,t)=\frac{X_i(f,t)\,X_j^*(f,t)}{|X_i(f,t)\,X_j^*(f,t)|+\varepsilon},\qquad
  \bm d_p=\bm r_i-\bm r_j ,
  \label{eq:phat}
\end{equation}
where $^*$ denotes complex conjugation and $\varepsilon=10^{-8}$ avoids division by zero.
The PHAT discards the source spectrum and keeps only the inter-channel phase,
which carries the spatial information~\citep{knapp1976gcc}.

\subsubsection{Physical Geometry Kernel}
For a query direction $\theta$ with unit vector
$\bm u(\theta)=(\cos\theta,\sin\theta)^\top$, a far-field plane wave reaches the
two microphones of pair $p$ with the time difference
$\tau_p(\theta)=\bm d_p^\top\bm u(\theta)/c$, where $c=343$\,m/s is the speed of sound. We
define the kernel
\begin{equation}
  \kappa_p(f;\theta)=e^{-\mathrm{i}2\pi f\,\tau_p(\theta)},\qquad
  \tilde C_p(f,t;\theta)=\kappa_p(f;\theta)\,C_p(f,t).
  \label{eq:steer}
\end{equation}
where $\mathrm{i}$ is the imaginary unit. If a source lies at $\theta$, its direct-path component in $\tilde C_p$ is real
and positive at every frequency, for every pair and every array. The kernel thus
maps geometry-specific phase patterns to a common, geometry-independent
representation. Summing $\operatorname{Re}\tilde C_p$ over $f$ and $p$ recovers
SRP-PHAT~\citep{dibiase2000srp}; GKNO instead replaces this fixed sum with learned
aggregations. The kernel has no parameters. The only other place where the
coordinates enter is a two-dimensional pair descriptor
$\bm g_p(\theta)=\big(\|\bm d_p\|,\ \bm d_p^\top\bm u(\theta)\big)/d_0$, with
$d_0=0.1$\,m. It informs the network about the aperture of the pair and the
expected delay.

\subsubsection{Kernel Integral over Microphone Pairs}
A two-layer perceptron $\psi:\R^{2F+2}\to\R^{D}$ with GELU
activations~\citep{hendrycks2016gelu}, shared by all pairs, frames, and directions,
lifts each phase-aligned pair spectrum to a feature vector of dimension $D$,
\begin{equation}
  \bm h_{p,t}(\theta)=\psi\Big(\big[\operatorname{Re}\tilde C_p(\cdot,t;\theta),\,
  \operatorname{Im}\tilde C_p(\cdot,t;\theta),\,\bm g_p(\theta)\big]\Big),
  \label{eq:lift}
\end{equation}
where $\tilde C_p(\cdot,t;\theta)\in\C^F$ stacks the $F$ frequency bins and
$\bm g_p(\theta)\in\R^2$ is the pair descriptor defined above.

\paragraph{Inter-pair attention.}
Reverberation and competing talkers corrupt different pairs to different degrees,
and whether a pair is reliable can only be judged by comparing it with the other
pairs. We therefore apply one pre-norm multi-head self-attention (MHA)
layer~\citep{vaswani2017attention} with layer normalization (LN)~\citep{ba2016layernorm}
across the pairs of the same frame and direction. Writing
$\bm h_{\cdot,t}(\theta)=\{\bm h_{p,t}(\theta)\}_{p\in\pairs}$ for the set of pair
features,
\begin{equation}
  \bm h_{\cdot,t}(\theta)\ \leftarrow\ \bm h_{\cdot,t}(\theta)
  +\MHA\big(\LN(\bm h_{\cdot,t}(\theta))\big).
  \label{eq:attn}
\end{equation}

\paragraph{Pair integral.}
The pair features are then averaged,
\begin{equation}
  \bm z_t(\theta)=\frac{1}{P}\sum_{p\in\pairs}\bm h_{p,t}(\theta),
  \label{eq:pairmean}
\end{equation}
which is an integral of the pair features over the empirical measure of the array's
pairs. Without the attention layer, each $\bm h_{p,t}$ depends on its own pair only, and
\eqref{eq:pairmean} is a sample average of the kernel integral
$\int\psi\big(\kappa_p\,C_p\big)\,\mathrm d\mu(p)$, where $\mu$ is the uniform measure on
$\pairs$; the attention layer makes the integrand depend on the other pairs as well. Because the attention is permutation
equivariant and the mean is permutation invariant, \eqref{eq:lift}--\eqref{eq:pairmean}
do not depend on the order of the pairs and accept any number of them. Microphones that fail at test time are handled by masking
the corresponding pairs.

\paragraph{Coherence-gated frequency weighting (GKNO-FW).}
The PHAT \eqref{eq:phat} gives every frequency bin the same weight, so bins
dominated by noise or late reverberation enter \eqref{eq:lift} on an equal footing
with clean ones; the frame weights of Eq.~\eqref{eq:temporal} can only discard whole frames. As an
extension we weight the bins of each pair by their \emph{spectral coherence},
the magnitude of the frame-averaged PHAT,
\begin{equation}
  \gamma_p(f)=\Big|\frac1T\sum_{t=1}^{T}C_p(f,t)\Big|\in[0,1],
  \qquad
  \beta_p(f)=2\,\mathrm{sigmoid}\big(\rho(\bm\gamma_p)\big)_f,
  \qquad
  C_p(f,t)\leftarrow \beta_p(f)\,C_p(f,t),
  \label{eq:fgate}
\end{equation}
applied before steering, where $\bm\gamma_p=(\gamma_p(f_1),\dots,\gamma_p(f_F))\in\R^F$,
the subscript $f$ selects the corresponding output, and $\rho:\R^F\to\R^F$ is a two-layer
MLP shared by all pairs (66K parameters) whose last layer is zero-initialized, so that
$\beta_p\equiv1$ and
training starts from GKNO. A directional source produces a stable inter-channel
phase across frames ($\gamma\to1$), whereas diffuse noise and reverberation do not
($\gamma\to0$). Because $\gamma_p$ does not change under a rotation of the array
or a reversal of the pair ($C_p\to C_p^*$), and $\rho$ is shared and acts per pair, the gate
preserves every statement of Proposition~\ref{prop:props}, including the condition for (P1). We evaluate this extension separately (Appendix~\ref{sec:fw}); it is
not part of the main model.

\subsubsection{Direction-Conditioned Temporal Aggregation}
Speech is sparse in time, and the reliability of a frame depends on the direction
under test: a frame dominated by one talker is informative for that talker's
direction and misleading for the other. We pool frames with bounded,
direction-conditioned weights,
\begin{equation}
  w_t(\theta)=\exp\!\Big(2\tanh\big(\tfrac12\,\bm a^\top\LN(\bm z_t(\theta))\big)\Big)\in[e^{-2},e^{2}],
  \qquad
  \bm z(\theta)=\frac{\sum_{t}w_t(\theta)\,\bm z_t(\theta)}{\sum_{t}w_t(\theta)},
  \label{eq:temporal}
\end{equation}
where $\bm a\in\R^D$ is learned and zero-initialized, so training starts from
uniform pooling. Bounding the weights prevents the pooling from collapsing onto a
single frame. Like \eqref{eq:pairmean}, \eqref{eq:temporal} is a set function over
frames, and it accepts any number of frames.

\subsubsection{Fourier Neural Operator on the Azimuth Circle}
The pooled features form a vector field $\bm z:\Sph\to\R^D$. A pointwise linear
projection gives $\bm v^{(0)}(\theta)\in\R^{W}$, where $W$ is the channel width. It is
followed by $L$ periodic Fourier layers~\citep{li2021fno},
\begin{equation}
  \bm v^{(l+1)}(\theta)=\GELU\Big(\mathcal F^{-1}\big[\bm A^{(l)}\cdot\mathcal F\bm v^{(l)}\big](\theta)
  +\bm B^{(l)}\bm v^{(l)}(\theta)\Big),\qquad l=0,\dots,L-1,
  \label{eq:fno}
\end{equation}
where $\mathcal F$ is the Fourier series on $\Sph$ truncated to its $N$ lowest modes (on a grid of $Q$ points at most $\lfloor Q/2\rfloor+1$ modes exist, so for $Q<46$ the highest modes are dropped)
(computed with the discrete Fourier transform on the query grid),
$\bm A^{(l)}\in\C^{W\times W\times N}$ are learned spectral weights that act on each mode
separately, and $\bm B^{(l)}\in\R^{W\times W}$ is a learned pointwise linear map. A pointwise
two-layer perceptron decodes $\bm v^{(L)}(\theta)$ into the logit $\ell(\theta)$. The Fourier layers couple
directions globally, which lets the network suppress the side lobes and
reflection-induced ghost peaks that remain after the kernel integral.

\subsubsection{Properties}
In practice \method{} is evaluated on a uniform grid $\Theta$ of $Q$ directions with spacing
$\Delta=2\pi/Q$, and we write $\mathcal G_\Theta(X,\bm r)(\theta)$, $\theta\in\Theta$, for the
resulting field; $\Theta+\phi$ denotes the grid rotated by $\phi$. The array enters
$\mathcal G_\Theta$ only through the oriented pairs $\{(C_p,\bm d_p)\}_{p\in\pairs}$. Listing a pair
as $(j,i)$ instead of $(i,j)$ replaces it by its \emph{reversal} $(C_p^*,-\bm d_p)$. Under the
reversal, $\tau_p\mapsto-\tau_p$ and $\kappa_p\mapsto\kappa_p^*$, hence $\tilde C_p\mapsto\tilde C_p^*$,
and the input $\bm x_{p,t}(\theta)$ of the lift \eqref{eq:lift} is mapped by the fixed linear involution
\begin{equation}
  \mathcal J:\ \big[\operatorname{Re}\tilde C_p,\ \operatorname{Im}\tilde C_p,\ g_{p,1},\ g_{p,2}\big]
  \ \longmapsto\
  \big[\operatorname{Re}\tilde C_p,\ -\operatorname{Im}\tilde C_p,\ g_{p,1},\ -g_{p,2}\big],
  \label{eq:reversal}
\end{equation}
where $g_{p,1}=\|\bm d_p\|/d_0$ and $g_{p,2}=\bm d_p^\top\bm u(\theta)/d_0$ are the two entries of $\bm g_p(\theta)$.
A relabeling of the microphones by a permutation $\pi$ of $\{1,\dots,M\}$ maps the pair
$(i,j)\in\pairs$ to $\{\pi(i),\pi(j)\}$. In the orientation $i<j$ used to define $\pairs$, it
therefore permutes the pairs and reverses exactly the pairs whose order it inverts,
$\{(i,j)\in\pairs:\pi(i)>\pi(j)\}$. This set is empty only for the identity, so every
non-trivial relabeling reverses at least one pair.

\begin{proposition}
\label{prop:props}
Let $\Theta$ be a uniform grid of $Q$ directions with spacing $\Delta$.
\begin{enumerate}[label=(\alph*),leftmargin=*,nosep]
  \item \emph{Pair order and cardinality.} $\mathcal G_\Theta$ does not depend on the order in
        which the pairs are listed, and it is defined for every $M\ge2$ (P2).
  \item \emph{Microphone relabeling.} If the lift satisfies $\psi\circ\mathcal J=\psi$, then
        $\mathcal G_\Theta$ is invariant to every relabeling of the microphones (P1). \method{}
        does not impose this condition, so (P1) is not guaranteed for any relabeling other than
        the identity.
  \item \emph{Rotation.} For every $\phi\in\R$ and every $\theta\in\Theta$,
        $\mathcal G_{\Theta+\phi}(X,\bm R_\phi\bm r)(\theta+\phi)=\mathcal G_\Theta(X,\bm r)(\theta)$.
        If $\phi$ is a multiple of $\Delta$, then $\Theta+\phi=\Theta$, and (P3) holds exactly on
        the fixed grid.
  \item \emph{Resolution.} No learned parameter depends on $Q$, so the same trained model defines
        $\mathcal G_\Theta$ for every $Q$ (P4).
\end{enumerate}
\end{proposition}
The proof is given in Appendix~\ref{app:proof}.

Three remarks qualify the proposition. First, (b) gives a sufficient condition that \method{} does not
enforce: the lift receives the sign of $\operatorname{Im}\tilde C_p$ and of $g_{p,2}$, which tell on
which side of $\theta$ the pair locates the source. Exact invariance would follow from the
symmetrized lift $\tfrac12(\psi+\psi\circ\mathcal J)$, at twice the cost of the lift, which
dominates the computation. \method{} is trained with the plain lift, and every pair is reversed with
probability $1/2$ during training (Section~\ref{sec:training}), which makes the training objective,
but not the network, symmetric under reversal; the symmetrized lift can be applied to the trained
model at inference, as measured below. Second, (c) holds for any angle only when the query grid rotates
with the array; on a fixed grid and for $\phi$ off the grid, the field is sampled at other
directions and equivariance is approximate (Appendix~\ref{app:rotation}). Third, (d) states that
the model is defined on every grid, not that fields computed on different grids agree at their
common directions, because the GELU in \eqref{eq:fno} is applied to grid samples; the error on
grids from $Q{=}36$ to $720$ is reported in Section~\ref{sec:complexity} (Table~\ref{tab:qsweep}).

To measure how far the trained model is from (P1), we evaluated \method{} on
the in-distribution test set with five random relabelings of the microphones per scene ($Q{=}360$, three seeds).
The error averaged over scenes changes by at most $0.17^\circ$ ($2.48^\circ$ with the original order,
$2.30$--$2.53^\circ$ after relabeling), but the error of a single scene changes by $0.86^\circ$ on
average, by more than $1^\circ$ in $14$--$15\%$ of the scenes, and by more than $10^\circ$ in about
$1\%$. (P1) thus holds approximately for the accuracy on a test set, but not for each scene.
With the symmetrized lift applied at inference to the same checkpoints, without retraining, the
error of a single scene changes by less than $0.03^\circ$ under the same relabelings, which is
floating-point error, so (P1) holds exactly. The scene-averaged error also decreases, from
$2.48^\circ$ to $2.35^\circ$, and it decreases for each of the three seeds (by $0.04$--$0.20^\circ$).
The symmetrized lift averages the two orientations of every pair, both of which the network has
seen during training; it doubles the cost of the lift. All other results in this paper use the
plain lift.
The cost is dominated by the lift, $\mathcal O(P\,T\,Q\,F\,D)$ for $Q$ query
directions. Frames are processed in chunks, which bounds memory independently
of $T$.

\subsection{Training and Inference}
\label{sec:training}

\paragraph{Target and loss.}
The target field is a wrapped Gaussian heat map
\begin{equation}
  y(\theta)=\max_{k\le K}\exp\!\big(-\delta(\theta,\theta_k)^2/2\sigma^2\big),
\end{equation}
where $\delta(\theta,\theta')\in[0,\pi]$ is the wrapped angular distance and $\sigma$ is the width of the target. The loss is the binary
cross-entropy between $\mathrm{sigmoid}(\ell(\theta))$ and $y(\theta)$, summed over
a uniform training grid of $Q_{\mathrm{tr}}$ directions.

\paragraph{Sharp target.}
The width $\sigma$ sets how close two sources can be and still be resolved. With
the common choice $\sigma=8^\circ$, the Gaussians of two sources $20^\circ$ apart
overlap strongly: midway between the sources the target is still $0.46$, so the valley
that separates the two peaks is shallow. A network trained on this target tends to
produce one merged peak, which no decoder can separate afterwards. With
$\sigma=4^\circ$ the target at the midpoint drops to $0.04$.
We use $\sigma=4^\circ$ and, to sample the narrower target adequately,
$Q_{\mathrm{tr}}=120$ ($3^\circ$ spacing). This is possible because of (P4): the
training grid is independent of the evaluation grid.

\paragraph{Augmentation.}
Per scene, we apply a random global rotation of the coordinates together with the
source azimuths. We also reverse each pair independently with probability $1/2$,
i.e., $(C_p,\bm d_p)\mapsto(C_p^*,-\bm d_p)$. Both act on the geometry only and
require no new simulation.

\paragraph{Inference.}
The field is evaluated on any uniform grid ($Q=72$ or $360$ in our experiments).
We take its global maximum and, for $K=2$, the largest local maximum at least
$\delta_{\min}=8^\circ$ away from it; each peak is refined by a three-point
parabolic fit. For $K=1$ only the global maximum is kept. The same decoder (with $\delta_{\min}=15^\circ$ when trained with
$\sigma=8^\circ$) is used for every baseline that outputs a heat map over directions
(Appendix~\ref{app:setup}).

\paragraph{Algorithm.}
Algorithm~\ref{alg:gkno} summarizes the forward pass of \method{} and the decoding of the source directions. Training uses the same forward pass on the grid of $Q_{\mathrm{tr}}$ directions, with the augmentation above applied to $(C_p,\bm d_p)$ and the binary cross-entropy against $y(\theta)$ as the loss.

\begin{algorithm}[htbp]
\caption{Forward pass and decoding of \method{}}
\label{alg:gkno}
\begin{algorithmic}[1]
\Require STFTs $X_m(f,t)$ and coordinates $\bm r_m$, $m=1,\dots,M$; query grid $\Theta$ of $Q$ directions; number of sources $K$
\Ensure Estimated azimuths $\hat\theta_1,\dots,\hat\theta_K$
\For{each pair $p=(i,j)\in\pairs$}
  \State Compute $C_p(f,t)$ and $\bm d_p$ by Eq.~\eqref{eq:phat} \Comment{phase transform}
\EndFor
\For{each query direction $\theta\in\Theta$}
  \For{each pair $p\in\pairs$ and frame $t$}
    \State $\tilde C_p(f,t;\theta)\gets\kappa_p(f;\theta)\,C_p(f,t)$ by Eq.~\eqref{eq:steer} \Comment{physical kernel, no parameters}
    \State $\bm h_{p,t}(\theta)\gets\psi\big([\operatorname{Re}\tilde C_p,\operatorname{Im}\tilde C_p,\bm g_p(\theta)]\big)$ by Eq.~\eqref{eq:lift} \Comment{lift}
  \EndFor
  \For{each frame $t$}
    \State Update $\{\bm h_{p,t}(\theta)\}_{p}$ by attention across pairs, Eq.~\eqref{eq:attn}
    \State $\bm z_t(\theta)\gets\frac1P\sum_{p}\bm h_{p,t}(\theta)$ by Eq.~\eqref{eq:pairmean} \Comment{pair integral}
  \EndFor
  \State $\bm z(\theta)\gets$ weighted mean of $\bm z_t(\theta)$ over frames with weights $w_t(\theta)$, Eq.~\eqref{eq:temporal}
\EndFor
\State $\bm v^{(0)}\gets$ pointwise linear projection of $\bm z$ on $\Theta$
\For{$l=0,\dots,L-1$}
  \State $\bm v^{(l+1)}\gets$ Fourier layer applied to $\bm v^{(l)}$, Eq.~\eqref{eq:fno} \Comment{couples all directions}
\EndFor
\State $\ell(\theta)\gets$ pointwise decoder applied to $\bm v^{(L)}(\theta)$, for all $\theta\in\Theta$
\State $\hat\theta_1,\dots,\hat\theta_K\gets$ the $K$ dominant peaks of $\ell$, at least $\delta_{\min}$ apart, refined by a parabolic fit
\end{algorithmic}
\end{algorithm}

\section{Experiments}
\label{sec:experiments}

Our design rests on three claims: one model trained on a few arrays should be as accurate as the strongest baselines, it should transfer to geometries it has never seen, and it should owe this transfer to the physical kernel. The experiments are organized around these claims. Section~\ref{sec:results} compares \method{} with the baselines on the training arrays and on unseen geometries. Section~\ref{sec:conditions} analyses the error across acoustic conditions and beyond the training ranges. Section~\ref{sec:real} tests the model on real recordings without fine-tuning, and Section~\ref{sec:specialist} measures what array-agnostic training and resolution-free inference cost. Finally, Section~\ref{sec:res-ablation} reports ablation studies that identify which component is responsible for which property and examines which capabilities of the operator formulation are obtained in practice. Supplementary analyses and detailed settings are in Appendices~\ref{app:additional-results} and~\ref{app:experimental_details}.

\subsection{Experimental Setup}
\label{sec:setup}
This subsection summarizes the setup; the full description of the data, the arrays, the baselines, the training protocol, and the statistical tests is in Appendix~\ref{app:setup}.

\paragraph{Data and arrays.}
Reverberant scenes with one or two talkers are simulated with the image method ($T_{60}$ of $0.2$--$0.7$\,s, SNR of $10$--$30$\,dB, 1\,s of LibriSpeech speech per scene). Training uses circular and random arrays with 4 or 6 microphones within a radius of $3$--$7$\,cm. The in-distribution test set follows the training distribution, and nine further test sets use layouts never seen in training: circular and random arrays with 3, 5, and 8 microphones (Circ-3/5/8, Rand-3/5/8), a glasses frame (Glasses), a hexagon with a centre microphone (Hex-7), and a large circle (CircL-6). Every simulated test set has 1{,}500 scenes.

\paragraph{Baselines.}
We compare against eight learned methods, IPDnet~\citep{wang2024ipdnet}, SRP-DNN~\citep{yang2022srpdnn}, Neural-SRP~\citep{grinstein2024neuralsrp}, Cross3D~\citep{diazguerra2021cross3d}, IcoDOA~\citep{diazguerra2023icodoa}, DeepSets~\citep{zaheer2017deepsets}, Set Transformer~\citep{lee2019settransformer}, and DeepONet~\citep{lu2021deeponet}, and six classical methods, SRP-PHAT~\citep{dibiase2000srp}, MUSIC~\citep{schmidt1986music}, NormMUSIC~\citep{salvati2014incoherent}, TOPS~\citep{yoon2006tops}, CSSM~\citep{wang1985cssm}, and WAVES~\citep{diclaudio2001waves}. All learned models are trained on the same data with the same budget and three seeds.

\paragraph{Implementation details.}
\method{} uses $F=256$ frequency bins, $D=192$, four attention heads, $W=64$, $L=3$ Fourier layers and $N=24$ modes, for 0.91M parameters in total. Pairs are padded and masked, so arrays of different sizes can share a batch.

\paragraph{Reporting conventions.}
The following conventions hold for every table and figure and are not repeated in the captions. Errors are mean absolute azimuth errors (MAE) in degrees over all sources, after matching the estimates to the ground truth by the best permutation; a value in parentheses is the median error. Results of learned methods are means over three training seeds, and $\pm$ gives the standard deviation over seeds. All models are evaluated without retraining or fine-tuning. The field is evaluated on $Q{=}72$ directions unless a caption states $Q{=}360$; methods marked $^\ddagger$ are defined on a fixed 72-point grid and are always evaluated there. The best value of a comparison is in bold and, when at least three methods are compared, the second best is underlined. The row or column of \method{} is shaded. A dash marks a setting in which a method cannot be evaluated. A row or column labelled $\Delta$ gives the paired difference \method{} $-$ baseline on identical scenes with a 95\% scene-bootstrap interval in brackets; we call a difference in MAE significant only when this interval excludes zero. In Table~\ref{tab:sig}, $^{*}$ and $^{\dagger}$ mark a significant two-sided Wilcoxon signed-rank test (Holm-corrected, $p<0.05$), which is a separate test and need not agree with the interval.

\subsection{Comparison with Baselines on Seen and Unseen Arrays}
\label{sec:results}

\begin{table*}[pos=htbp]
\centering
\small
\caption{In-distribution results and mean MAE over the nine unseen arrays (OOD).}
\label{tab:main}
\setlength{\tabcolsep}{4pt}
\begin{adjustbox}{max width=\textwidth}
\begin{tabular}{lrccccccc}
\toprule
\rowcolor{oursbg}Method & Params & MAE$\downarrow$ & MAE$_{Q=360}\downarrow$ & MAE$_{K=1}\downarrow$ & MAE$_{K=2}\downarrow$ & Median$\downarrow$ & Acc@10$^\circ\uparrow$ & OOD MAE$\downarrow$ \\
\midrule
SRP-PHAT & 0 & 17.41 & 16.07 & 3.62 & 24.30 & 3.36 & 73.02 & 16.02 \\
MUSIC & 0 & 22.48 & 22.83 & 6.65 & 30.40 & 5.69 & 63.78 & 24.68 \\
NormMUSIC & 0 & 17.16 & 17.02 & 4.01 & 23.74 & 2.82 & 76.80 & 15.93 \\
TOPS & 0 & 20.36 & 20.31 & 3.38 & 28.85 & 3.45 & 71.78 & 18.61 \\
CSSM & 0 & 42.74 & 42.71 & 24.71 & 51.76 & 24.80 & 30.00 & 43.20 \\
WAVES & 0 & 39.63 & 40.29 & 17.78 & 50.55 & 19.81 & 34.76 & 41.24 \\
\midrule
IPDnet & 0.77M & \textbf{2.81{\scriptsize$\pm$0.09}} & \underline{2.80{\scriptsize$\pm$0.09}} & 1.82{\scriptsize$\pm$0.03} & \textbf{3.31{\scriptsize$\pm$0.15}} & 1.58{\scriptsize$\pm$0.07} & \textbf{96.43{\scriptsize$\pm$0.22}} & \textbf{3.33{\scriptsize$\pm$0.11}} \\
SRP-DNN & 0.86M & 3.02{\scriptsize$\pm$0.03} & 3.04{\scriptsize$\pm$0.05} & \textbf{1.24{\scriptsize$\pm$0.01}} & 3.91{\scriptsize$\pm$0.04} & \underline{1.34{\scriptsize$\pm$0.05}} & 93.07{\scriptsize$\pm$0.18} & \underline{3.42}{\scriptsize$\pm$0.01} \\
Neural-SRP & 0.84M & 8.77{\scriptsize$\pm$0.09} & -- & 2.93{\scriptsize$\pm$0.07} & 11.68{\scriptsize$\pm$0.12} & 3.11{\scriptsize$\pm$0.12} & 86.70{\scriptsize$\pm$0.22} & 10.94{\scriptsize$\pm$0.13} \\
Cross3D & 3.01M & 8.87{\scriptsize$\pm$0.46} & -- & 5.61{\scriptsize$\pm$1.08} & 10.50{\scriptsize$\pm$0.16} & 4.82{\scriptsize$\pm$0.17} & 76.81{\scriptsize$\pm$0.33} & 9.12{\scriptsize$\pm$0.48} \\
IcoDOA & 0.29M & 6.85{\scriptsize$\pm$0.36} & -- & 3.06{\scriptsize$\pm$0.10} & 8.74{\scriptsize$\pm$0.52} & 3.28{\scriptsize$\pm$0.32} & 81.94{\scriptsize$\pm$1.58} & 7.57{\scriptsize$\pm$0.25} \\
DeepSets & 1.02M & 10.60{\scriptsize$\pm$0.22} & -- & 3.12{\scriptsize$\pm$0.11} & 14.34{\scriptsize$\pm$0.30} & 3.56{\scriptsize$\pm$0.17} & 79.27{\scriptsize$\pm$0.65} & 12.08{\scriptsize$\pm$0.20} \\
Set Transformer & 1.13M & 12.06{\scriptsize$\pm$1.91} & -- & 4.09{\scriptsize$\pm$0.49} & 16.05{\scriptsize$\pm$2.62} & 4.82{\scriptsize$\pm$0.82} & 73.14{\scriptsize$\pm$5.11} & 14.01{\scriptsize$\pm$2.32} \\
DeepONet & 1.16M & 11.24{\scriptsize$\pm$0.66} & 10.05{\scriptsize$\pm$0.71} & 3.37{\scriptsize$\pm$0.20} & 15.18{\scriptsize$\pm$0.95} & 3.82{\scriptsize$\pm$0.24} & 77.97{\scriptsize$\pm$0.93} & 12.95{\scriptsize$\pm$0.52} \\
\midrule
\rowcolor{oursbg}GKNO (ours) & 0.91M & \underline{2.97{\scriptsize$\pm$0.08}} & \textbf{2.78{\scriptsize$\pm$0.03}} & \underline{1.57{\scriptsize$\pm$0.00}} & \underline{3.68{\scriptsize$\pm$0.12}} & \textbf{1.15{\scriptsize$\pm$0.03}} & \underline{95.53{\scriptsize$\pm$0.18}} & \underline{3.42{\scriptsize$\pm$0.13}} \\
\bottomrule
\end{tabular}
\end{adjustbox}
\end{table*}

\paragraph{Overall performance.}
We first examine whether a single array-agnostic model matches the accuracy of the strongest baselines on the training array family. Table~\ref{tab:main} shows that, on the $5^\circ$ grid, \method{} (0.91M parameters) reaches an in-distribution MAE of $2.97\pm0.08^\circ$. It is the second-best method after IPDnet ($2.81\pm0.09^\circ$) and ahead of SRP-DNN ($3.02\pm0.03^\circ$). Because the operator is resolution-free, the same trained model can be queried on a $1^\circ$ grid, where it obtains $2.78\pm0.03^\circ$, the lowest MAE of all methods at this resolution (IPDnet: $2.80\pm0.09^\circ$), with a third of the standard deviation of IPDnet across seeds. \method{} also has the lowest median error of all methods: $1.15^\circ$, against $1.58^\circ$ for IPDnet and $1.34^\circ$ for SRP-DNN (on the $1^\circ$ grid: $1.03^\circ$, $1.56^\circ$, and $1.33^\circ$). Its remaining gap to IPDnet lies in the tail, as \method{} makes more gross errors in two-source scenes: its $K{=}2$ MAE is $3.68^\circ$ against $3.31^\circ$, and its Acc@10$^\circ$ is $95.5\%$ against $96.4\%$. The other learned set and operator models (DeepSets, Set Transformer, DeepONet), Neural-SRP, and the SRP-map CNNs (Cross3D, IcoDOA) are 2--4 times worse. Thus, one array-agnostic model achieves state-of-the-art accuracy and is more precise in the typical scene.

\paragraph{Paired comparison.}
Because the differences between the three strongest methods are small, we compare them on identical scenes (Table~\ref{tab:sig} in Appendix~\ref{app:realdelta}). At $Q{=}360$, the paired differences in MAE are $-0.02^\circ$ against IPDnet and $-0.26^\circ$ against SRP-DNN, and the 95\% bootstrap intervals bound both to about $\pm0.3^\circ$. The per-scene comparison is clearer, because the MAE is dominated by a few gross errors: the median per-scene difference between \method{} and IPDnet is $-0.31^\circ$, and the signed-rank test favours \method{} ($p<10^{-20}$). Thus, \method{} is the more precise method when it localizes a source correctly, and its remaining errors are rare but large.

\paragraph{Classical methods.}
Subspace and steered-response methods are far behind every learned model in this setting. With small apertures ($3$--$7$\,cm radius), reverberation up to 0.7\,s, and two simultaneous talkers, their broadband spectra show merged or spurious peaks, and their $K{=}2$ MAE is $24$--$52^\circ$. The implementation is not at fault, since SRP-PHAT reaches $3.6^\circ$ for single sources. CSSM and WAVES depend on a reliable initial DOA for frequency focusing, and they fail here.

\label{sec:res-ood}

\begin{table*}[pos=htbp]
\centering
\small
\caption{MAE on the nine unseen array geometries.}
\label{tab:ood}
\setlength{\tabcolsep}{4pt}
\begin{adjustbox}{max width=\textwidth}
\begin{tabular}{lccccccccc}
\toprule
\rowcolor{oursbg}Method & Circ-3 & Circ-5 & Circ-8 & Rand-3 & Rand-5 & Rand-8 & Glasses & Hex-7 & CircL-6 \\
\midrule
SRP-PHAT & 15.06 & 13.08 & 12.81 & 27.81 & 21.54 & 18.94 & 15.23 & 12.60 & 7.10 \\
MUSIC & 45.32 & 15.88 & 15.16 & 40.47 & 22.87 & 20.03 & 27.96 & 17.41 & 16.98 \\
NormMUSIC & 16.08 & 12.03 & 11.95 & 25.84 & 18.49 & 14.51 & 20.68 & 13.94 & 9.86 \\
TOPS & 18.09 & 15.06 & 14.32 & 30.72 & 23.11 & 18.29 & 21.46 & 16.08 & 10.39 \\
CSSM & 49.33 & 39.32 & 35.17 & 49.64 & 43.70 & 39.70 & 48.96 & 36.92 & 46.04 \\
WAVES & 48.15 & 36.24 & 32.38 & 46.63 & 40.09 & 36.27 & 47.53 & 35.14 & 48.72 \\
\midrule
IPDnet & \underline{2.96} & 2.11 & 2.02 & \textbf{6.77} & \underline{3.31} & \underline{2.78} & \underline{5.12} & \underline{2.30} & 2.61 \\
SRP-DNN & \textbf{2.70} & \textbf{1.74} & \underline{1.69} & \underline{8.65} & 4.04 & 2.87 & 5.85 & \textbf{1.53} & \textbf{1.69} \\
Neural-SRP & 9.95 & 7.84 & 8.33 & 15.90 & 10.21 & 9.93 & 15.97 & 8.77 & 11.53 \\
Cross3D & 10.40 & 7.22 & 6.76 & 17.21 & 9.17 & 7.87 & 9.88 & 6.62 & 6.97 \\
IcoDOA & 9.75 & 5.52 & 4.61 & 14.08 & 7.60 & 5.71 & 9.82 & 4.78 & 6.28 \\
DeepSets & 12.26 & 8.33 & 7.92 & 19.93 & 12.60 & 8.62 & 17.87 & 7.90 & 13.23 \\
Set Transformer & 14.95 & 10.19 & 8.74 & 24.22 & 13.75 & 9.78 & 20.00 & 9.25 & 15.17 \\
DeepONet & 13.08 & 9.03 & 8.57 & 21.19 & 13.11 & 9.47 & 17.83 & 9.07 & 15.18 \\
\midrule
\rowcolor{oursbg}GKNO (ours) & 4.40 & \underline{1.83} & \textbf{1.59} & 9.67 & \textbf{3.07} & \textbf{2.30} & \textbf{4.36} & \textbf{1.53} & \underline{1.99} \\
\bottomrule
\end{tabular}
\end{adjustbox}
\end{table*}

\paragraph{Unseen arrays.}
We next examine whether the model transfers to array geometries that were never seen in training. Table~\ref{tab:ood} shows that \method{} has the lowest error on four of the nine unseen layouts (Circ-8, Rand-5, Rand-8, Glasses), is level with SRP-DNN on Hex-7 ($1.53^\circ$ for both), and is second on two (Circ-5, CircL-6). Its mean MAE over the nine layouts (OOD in the tables) is $3.42^\circ$, equal to SRP-DNN and close to IPDnet ($3.33^\circ$). On the pooled unseen arrays, the paired differences in MAE are $-0.03^\circ$ against IPDnet and $-0.09^\circ$ against SRP-DNN, and the median per-scene difference to IPDnet is $-0.33^\circ$, again favoured by the signed-rank test ($p<10^{-20}$). In the paired tests (Table~\ref{tab:sig} in Appendix~\ref{app:realdelta}), \method{} has a significantly lower MAE than IPDnet on seven of the nine unseen arrays (all except Circ-3 and Rand-3), and than SRP-DNN on four (Circ-8, Rand-5, Rand-8, Glasses). On each of these sets the bootstrap interval excludes zero and, except against SRP-DNN on Circ-8, the Holm-corrected signed-rank test also favours \method{}; the bootstrap intervals themselves are not corrected for multiplicity, and on Rand-5 the interval against IPDnet only just excludes zero ($[-0.58, -0.03]$). Arrays with three microphones are the only layouts on which \method{} is significantly worse (Section~\ref{sec:discussion}). It obtains $4.40^\circ$ on Circ-3 and $9.67^\circ$ on Rand-3, against $2.70^\circ$ and $6.77^\circ$ for the best baseline. Thus, \method{} transfers to unseen geometries with at least four microphones.

\begin{table*}[pos=htbp]
\centering
\small
\caption{Robustness on the in-distribution test set: coordinate errors (std.\ $\sigma$) and one microphone removed.}
\label{tab:robust}
\setlength{\tabcolsep}{4pt}
\begin{adjustbox}{max width=\textwidth}
\begin{tabular}{lccccc}
\toprule
\rowcolor{oursbg}Method & Clean & $\sigma{=}5$\,mm & $\sigma{=}10$\,mm & $\sigma{=}20$\,mm & Drop 1 mic \\
\midrule
SRP-PHAT & 17.41 & 21.03 & 28.74 & 42.04 & 19.32 \\
MUSIC & 22.48 & 25.30 & 33.10 & 47.77 & 31.06 \\
NormMUSIC & 17.16 & 20.67 & 29.33 & 44.32 & 19.22 \\
TOPS & 20.36 & 22.22 & 30.07 & 45.15 & 22.60 \\
CSSM & 42.74 & 44.25 & 48.23 & 54.13 & 45.37 \\
WAVES & 39.63 & 42.09 & 44.84 & 52.19 & 42.59 \\
\midrule
IPDnet & \textbf{2.81{\scriptsize$\pm$0.09}} & \underline{6.85{\scriptsize$\pm$0.34}} & 16.18{\scriptsize$\pm$0.22} & 35.69{\scriptsize$\pm$0.20} & \textbf{4.14{\scriptsize$\pm$0.34}} \\
SRP-DNN & 3.02{\scriptsize$\pm$0.03} & \textbf{6.10{\scriptsize$\pm$0.16}} & \underline{14.78{\scriptsize$\pm$0.10}} & 34.78{\scriptsize$\pm$0.27} & \underline{4.36{\scriptsize$\pm$0.14}} \\
Neural-SRP & 8.77{\scriptsize$\pm$0.09} & 12.21{\scriptsize$\pm$0.26} & 19.69{\scriptsize$\pm$0.94} & 34.17{\scriptsize$\pm$0.94} & 10.46{\scriptsize$\pm$0.23} \\
Cross3D & 8.87{\scriptsize$\pm$0.46} & 11.21{\scriptsize$\pm$0.72} & 16.64{\scriptsize$\pm$0.36} & \underline{30.88{\scriptsize$\pm$1.08}} & 11.11{\scriptsize$\pm$0.51} \\
IcoDOA & 6.85{\scriptsize$\pm$0.36} & 9.41{\scriptsize$\pm$0.25} & \textbf{14.74{\scriptsize$\pm$0.22}} & \textbf{29.01{\scriptsize$\pm$0.26}} & 9.30{\scriptsize$\pm$0.33} \\
DeepSets & 10.60{\scriptsize$\pm$0.22} & 13.75{\scriptsize$\pm$0.12} & 19.32{\scriptsize$\pm$0.39} & 33.63{\scriptsize$\pm$0.68} & 13.27{\scriptsize$\pm$0.24} \\
Set Transformer & 12.06{\scriptsize$\pm$1.91} & 14.80{\scriptsize$\pm$2.12} & 19.87{\scriptsize$\pm$1.83} & 32.37{\scriptsize$\pm$1.61} & 15.63{\scriptsize$\pm$2.51} \\
DeepONet & 11.24{\scriptsize$\pm$0.66} & 14.87{\scriptsize$\pm$0.59} & 21.77{\scriptsize$\pm$0.57} & 36.09{\scriptsize$\pm$0.47} & 13.88{\scriptsize$\pm$0.56} \\
\midrule
\rowcolor{oursbg}GKNO (ours) & \underline{2.97{\scriptsize$\pm$0.08}} & 7.15{\scriptsize$\pm$0.10} & 15.70{\scriptsize$\pm$0.36} & 32.93{\scriptsize$\pm$0.26} & 4.74{\scriptsize$\pm$0.15} \\
\bottomrule
\end{tabular}
\end{adjustbox}
\end{table*}

\paragraph{Robustness.}
Table~\ref{tab:robust} reports the error when the coordinates given to the model are perturbed or one microphone is removed. All methods degrade quickly with coordinate errors, because a 10\,mm error is a large fraction of a $3$--$7$\,cm aperture. For small errors (5\,mm), SRP-DNN and IPDnet degrade least ($6.10^\circ$ and $6.85^\circ$), and \method{} reaches $7.15^\circ$. For large errors (20\,mm), the errors of all three methods exceed $30^\circ$ ($32.9^\circ$ for \method{}, $34.8^\circ$ and $35.7^\circ$ for SRP-DNN and IPDnet), so none of them is usable at this level of miscalibration. With one microphone removed, \method{} reaches $4.74^\circ$ (IPDnet $4.14^\circ$, SRP-DNN $4.36^\circ$) without retraining, since the pair set simply shrinks.

\subsection{Performance Across and Beyond the Training Conditions}
\label{sec:conditions}

\begin{figure}[pos=htbp]
\centering
\includegraphics[width=\textwidth]{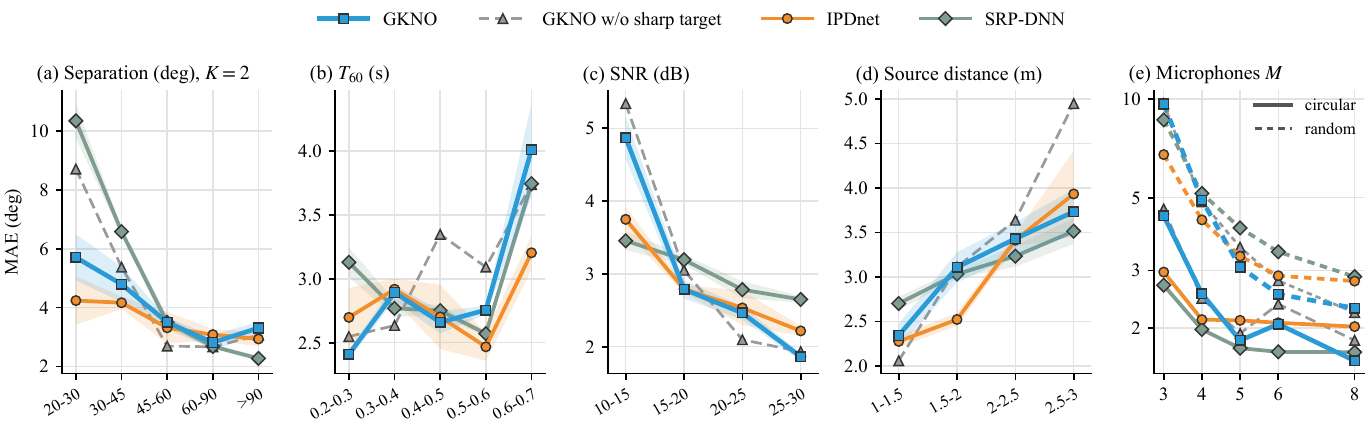}
\caption{MAE by source separation, $T_{60}$, SNR, and source distance on the in-distribution test set, and by the number of microphones on unseen arrays.}
\label{fig:conditions}
\end{figure}

We next examine how the error depends on the conditions. As shown in Fig.~\ref{fig:conditions}, we split the in-distribution error by acoustic condition, show it against the number of microphones, and compare it with the two strongest baselines, IPDnet and SRP-DNN.

\paragraph{Close sources.}
All methods are accurate for well-separated sources ($>60^\circ$). For close sources ($20$--$30^\circ$), \method{} ($5.71^\circ$) is far better than SRP-DNN ($10.35^\circ$) but behind IPDnet ($4.24^\circ$). Its errors are concentrated in few scenes: both sources are within $10^\circ$ in $87.9\%$ of these scenes, against $86.6\%$ for IPDnet and $51.5\%$ for SRP-DNN. The sharp target is responsible for much of this, since with the wide target the error at $20$--$30^\circ$ is $8.72^\circ$. \method{} and IPDnet degrade similarly with distance (\method{} $2.34\to3.73^\circ$ from $1$--$1.5$\,m to $2.5$--$3$\,m; IPDnet $2.28\to3.93^\circ$), with \method{} slightly better at the largest distances.

\paragraph{Adverse acoustics and small arrays.}
\method{} is the most accurate method at high SNR ($25$--$30$\,dB: $1.86^\circ$ against $2.22^\circ$ and $2.65^\circ$) but the least accurate at low SNR ($10$--$15$\,dB: $4.87^\circ$ against $3.75^\circ$ and $3.45^\circ$) and in the most reverberant rooms ($T_{60}{=}0.6$--$0.7$\,s: $4.01^\circ$ against $3.20^\circ$ and $3.74^\circ$). \method{} improves fastest as microphones are added: on circular arrays its error drops from $4.40^\circ$ ($M{=}3$) to $1.59^\circ$ ($M{=}8$), the best value at $M{=}8$, while IPDnet stays around $2.0^\circ$ for $M\geq5$. With $M\leq4$ (three to six pairs), however, it is behind both baselines. Thus, \method{} is most accurate with clean signals and many microphones, and least accurate with noisy signals, strong reverberation, and few microphones.

\label{sec:b123}

\begin{table}[pos=htbp]
\centering
\small
\caption{Evaluation outside the training conditions ($Q{=}360$).}
\label{tab:b123}
\setlength{\tabcolsep}{4pt}
\begin{adjustbox}{max width=\textwidth}
\begin{tabular}{lccccccccc}
\toprule
 & \multicolumn{5}{c}{Signal length} & \multicolumn{2}{c}{Array size} & \multicolumn{2}{c}{Source distance} \\
\cmidrule(lr){2-6}\cmidrule(lr){7-8}\cmidrule(lr){9-10}
\rowcolor{oursbg}Method & 0.25\,s & 0.5\,s & 1\,s & 2\,s & 4\,s & Circ-12 & Circ-16 & 0.3--1\,m & 3--5\,m \\
 & ($T{=}14$) & ($T{=}30$) & ($T{=}61$) & ($T{=}123$) & ($T{=}249$) & ($P{=}66$) & ($P{=}120$) & & \\
\midrule
SRP-PHAT & 22.73 & 19.85 & 17.48 & 16.29 & 16.05 & 13.51 & 13.37 & 17.24 & 27.74 \\
MUSIC & 26.04 & 24.24 & 22.69 & 23.24 & 22.57 & 15.40 & 16.33 & 22.52 & 30.86 \\
NormMUSIC & 20.10 & 18.06 & 16.31 & 15.33 & 14.92 & 10.63 & 10.83 & 15.82 & 24.75 \\
TOPS & 26.23 & 22.15 & 19.10 & 18.14 & 17.50 & 14.53 & 14.07 & 17.22 & 29.19 \\
CSSM & 44.30 & 43.41 & 43.44 & 43.11 & 43.35 & 35.39 & 35.41 & 37.09 & 52.57 \\
WAVES & 41.91 & 40.49 & 39.59 & 40.46 & 39.86 & 32.21 & 31.94 & 34.82 & 50.90 \\
\midrule
IPDnet & \underline{13.57} & \underline{5.86} & 3.07 & \underline{2.29} & \underline{2.11} & 1.99 & 2.02 & 6.89 & \textbf{3.92} \\
SRP-DNN & 18.80 & 7.13 & \underline{2.99} & 2.95 & 3.02 & \underline{1.45} & \underline{1.51} & 8.82 & 4.98 \\
Neural-SRP $^\ddagger$ & 24.51 & 15.33 & 10.22 & 9.17 & 14.36 & 8.25 & 8.73 & 9.10 & 17.84 \\
Cross3D $^\ddagger$ & 29.63 & 13.30 & 8.66 & 7.24 & 6.46 & 6.24 & 6.50 & 8.46 & 9.43 \\
IcoDOA $^\ddagger$ & 30.36 & 17.26 & 6.74 & 10.22 & 14.67 & 4.42 & 4.18 & \underline{6.61} & 8.07 \\
DeepSets $^\ddagger$ & 15.75 & 12.14 & 10.37 & 10.22 & 9.48 & 7.73 & 7.48 & 8.62 & 18.97 \\
Set Transformer $^\ddagger$ & 17.95 & 14.03 & 12.43 & 11.49 & 11.11 & 8.89 & 8.68 & 10.53 & 19.46 \\
DeepONet & 15.96 & 11.76 & 10.04 & 9.18 & 8.88 & 7.43 & 7.61 & 8.30 & 18.75 \\
\midrule
\rowcolor{oursbg}GKNO (ours) & \textbf{9.65} & \textbf{4.90} & \textbf{2.80} & \textbf{1.77} & \textbf{1.46} & \textbf{1.44} & \textbf{1.41} & \textbf{4.83} & \underline{4.59} \\
\midrule
$\Delta$ vs.\ IPDnet & \shortstack{$-2.56$\\{[}$-3.40$, $-1.73${]}} & \shortstack{$-0.74$\\{[}$-1.21$, $-0.27${]}} & \shortstack{$-0.32$\\{[}$-0.57$, $-0.07${]}} & \shortstack{$-0.54$\\{[}$-0.70$, $-0.38${]}} & \shortstack{$-0.66$\\{[}$-0.78$, $-0.55${]}} & \shortstack{$-0.54$\\{[}$-0.69$, $-0.40${]}} & \shortstack{$-0.60$\\{[}$-0.73$, $-0.47${]}} & \shortstack{$-2.29$\\{[}$-2.95$, $-1.66${]}} & \shortstack{$+0.56$\\{[}$+0.24$, $+0.90${]}} \\
\bottomrule
\end{tabular}
\end{adjustbox}
\end{table}

All models were trained on 1\,s signals, 4--6 microphones, and sources at $1$--$3$\,m. To test whether they extend beyond these ranges, Table~\ref{tab:b123} evaluates them without retraining on new test sets that use the same simulator and test speakers as the in-distribution test set and change one factor at a time.

\paragraph{Signal length.}
Because the frame aggregation is a weighted mean over a set of frames, \method{} accepts any number of frames. Its error falls steadily with longer signals, from $9.65^\circ$ at $0.25$\,s to $1.46^\circ$ at 4\,s, and it is the most accurate method at every length (Table~\ref{tab:b123}). The margin grows on both sides of the training length: IPDnet improves less with longer signals ($3.07\to2.11^\circ$ from 1 to 4\,s, against $2.80\to1.46^\circ$ for \method{}), and SRP-DNN, whose recurrent layers were trained on 61 frames, does not improve beyond 1\,s at all. Neural-SRP and IcoDOA, whose temporal layers were also trained on 61 frames, even become less accurate with longer signals ($10.22\to14.36^\circ$ and $6.74\to14.67^\circ$ from 1 to 4\,s). On very short signals ($0.25$\,s) all methods degrade, and \method{} remains the most accurate. The classical methods and the remaining learned baselines stay far behind at every length (MAE above $6^\circ$).

\paragraph{Larger arrays.}
With 12 and 16 microphones (66 and 120 pairs, against at most 15 in training), the error of \method{} stays low ($1.44^\circ$ and $1.41^\circ$), so the pair integral and the attention work with many more pairs than were seen in training. It is significantly better than IPDnet and as accurate as SRP-DNN on these regular arrays ($1.44^\circ$ against $1.45^\circ$, and $1.41^\circ$ against $1.51^\circ$; we did not run a paired test against SRP-DNN here). The price is speed: $119$\,ms per second of audio at $M{=}16$, against $13$\,ms for IPDnet (Section~\ref{sec:complexity}).

\paragraph{Source distance.}
Near sources ($0.3$--$1$\,m) are much harder for the three strongest methods, and \method{} has the lowest error (MAE $4.83^\circ$ against $6.61^\circ$ for IcoDOA and $6.89^\circ$ for IPDnet). The error comes almost entirely from sources at a high elevation: the sources are $1.2$--$1.9$\,m high and the array $0.8$--$1.5$\,m, so a near source can be seen up to $60^\circ$ above the array plane, where the horizontal projection shortens all delays. For \method{} the MAE is $1.0^\circ$ below $30^\circ$ elevation and $10.1^\circ$ above $45^\circ$ (IPDnet $1.6^\circ$ and $15.3^\circ$). Far sources ($3$--$5$\,m) have a lower direct-to-reverberant ratio. Here IPDnet is better ($3.92^\circ$ against $4.59^\circ$).

\begin{table}[pos=htbp]
\centering
\small
\caption{White versus diffuse noise on the same scenes ($Q{=}360$).}
\label{tab:diffuse}
\setlength{\tabcolsep}{4pt}
\begin{adjustbox}{max width=\textwidth}
\begin{tabular}{lcccc}
\toprule
 & \multicolumn{2}{c}{SNR $10$--$30$\,dB} & \multicolumn{2}{c}{SNR $0$--$10$\,dB} \\
 \cmidrule(lr){2-3}\cmidrule(lr){4-5}
\rowcolor{oursbg}Method & White & Diffuse & White & Diffuse \\
\midrule
IPDnet & \underline{2.94}$\pm$0.04 (1.51) & \textbf{3.02}$\pm$0.06 (1.56) & \underline{9.22}$\pm$0.95 (3.18) & \underline{9.12}$\pm$0.98 (3.30) \\
SRP-DNN & 3.09$\pm$0.10 (\underline{1.32}) & 3.29$\pm$0.10 (\underline{1.38}) & \textbf{6.37}$\pm$0.15 (\textbf{2.42}) & \textbf{7.38}$\pm$0.11 (\textbf{2.85}) \\
\rowcolor{oursbg}GKNO (ours) & \textbf{2.64}$\pm$0.03 (\textbf{0.99}) & \underline{3.21}$\pm$0.06 (\textbf{1.01}) & 9.96$\pm$0.15 (\underline{2.83}) & 11.93$\pm$0.49 (\underline{3.24}) \\
\bottomrule
\end{tabular}
\end{adjustbox}
\end{table}

\paragraph{Diffuse noise and lower SNR.}
All other test sets use spatially white sensor noise, which is uncorrelated between microphones. Real background noise is often closer to a spherically diffuse field, which is strongly correlated between close microphones at low frequencies (coherence $\mathrm{sinc}(2fd/c)$ for spacing $d$). We therefore generated two pairs of test sets in which the same scenes are corrupted once by white and once by diffuse noise, at the training SNR range and at $0$--$10$\,dB, which none of the models saw in training (Table~\ref{tab:diffuse}; paired differences in Table~\ref{tab:diffusedelta}). At $10$--$30$\,dB, diffuse noise raises the MAE of \method{} by $0.49^\circ$, more than that of IPDnet ($+0.10^\circ$, not significant) and SRP-DNN ($+0.19^\circ$). \method{} is significantly more accurate than IPDnet with white noise, but with diffuse noise its mean error is not significantly different from either baseline; it still has the lowest median ($1.01^\circ$ against $1.56^\circ$ and $1.38^\circ$) and the lower error in $62\%$ of the scenes against IPDnet. At $0$--$10$\,dB, \method{} is the least accurate method with both noise fields, and diffuse noise widens the gap: $11.93^\circ$ against $9.12^\circ$ for IPDnet and $7.38^\circ$ for SRP-DNN.

\subsection{Zero-Shot Transfer to Real Recordings}
\label{sec:real}

\begin{table}[pos=htbp]
\centering
\small
\caption{Real one-talker recordings (RealMAN, $Q{=}360$).}
\label{tab:real}
\setlength{\tabcolsep}{4pt}
\begin{adjustbox}{max width=\textwidth}
\begin{tabular}{lccccccc}
\toprule
 & \multicolumn{5}{c}{Uniform circular} & \multicolumn{2}{c}{Mixed} \\
 \cmidrule(lr){2-6}\cmidrule(lr){7-8}
\rowcolor{oursbg}Method & 4 mics, 3\,cm & 8 mics, 3\,cm & 4 mics, 6\,cm & 8 mics, 6\,cm & 8 mics, 9\,cm & 4 mics, 3\,cm + centre & Irregular, 6 mics \\
\midrule
SRP-PHAT & 16.16 (2.22) & 14.74 (1.64) & 13.06 (1.36) & 11.25 (1.18) & 10.37 (\underline{0.89}) & 16.44 (2.22) & 11.56 (\underline{1.80}) \\
MUSIC & 12.66 (2.41) & 11.88 (1.46) & 13.01 (1.57) & 10.99 (1.34) & 9.95 (1.06) & 12.84 (2.38) & 11.55 (2.18) \\
NormMUSIC & 11.33 (\underline{1.84}) & 10.32 (\underline{1.25}) & 10.10 (\textbf{1.19}) & 8.40 (\textbf{1.03}) & \underline{7.46} (\textbf{0.85}) & \underline{11.74} (\textbf{1.83}) & \underline{9.04} (1.82) \\
TOPS & 14.33 (2.31) & 12.46 (2.50) & 13.69 (2.21) & 10.21 (1.56) & 8.75 (1.18) & 14.09 (2.21) & 10.90 (2.00) \\
CSSM & 28.57 (8.71) & 32.95 (10.12) & 22.60 (7.47) & 15.13 (3.37) & 13.78 (2.85) & 27.47 (8.37) & 27.75 (9.61) \\
WAVES & 33.63 (14.68) & 31.60 (16.62) & 29.46 (16.30) & 12.70 (3.33) & 15.11 (4.21) & 29.16 (12.51) & 28.49 (10.14) \\
\midrule
IPDnet & 11.60 (2.57) & 10.56 (2.69) & 9.43 (2.29) & 8.98 (2.22) & 9.37 (1.26) & 12.25 (2.90) & 10.74 (2.29) \\
SRP-DNN & \underline{9.23} (2.38) & \underline{7.77} (1.83) & \textbf{7.42} (1.37) & \textbf{6.94} (1.14) & \textbf{6.54} (1.04) & \textbf{10.06} (2.44) & \textbf{7.34} (\textbf{1.65}) \\
Neural-SRP $^\ddagger$ & 20.84 (4.19) & 13.15 (2.93) & 19.92 (4.06) & 13.63 (2.73) & 15.53 (3.65) & 18.25 (4.15) & 18.31 (4.65) \\
Cross3D $^\ddagger$ & 23.60 (6.90) & 23.96 (6.37) & 20.07 (5.65) & 22.04 (5.94) & 21.16 (5.91) & 25.56 (6.93) & 21.36 (6.38) \\
IcoDOA $^\ddagger$ & 26.36 (4.76) & 30.06 (4.37) & 25.70 (6.01) & 28.30 (4.43) & 27.88 (5.52) & 30.69 (5.01) & 27.86 (6.61) \\
DeepSets $^\ddagger$ & 19.90 (5.69) & 17.54 (4.08) & 16.95 (4.92) & 15.82 (3.31) & 17.49 (3.98) & 20.34 (5.43) & 16.94 (4.35) \\
Set Transformer $^\ddagger$ & 23.27 (6.07) & 18.92 (4.47) & 21.16 (6.07) & 17.59 (4.06) & 18.54 (5.30) & 21.95 (5.95) & 19.61 (5.17) \\
DeepONet & 18.92 (5.45) & 16.59 (4.22) & 17.27 (5.33) & 15.22 (3.76) & 15.01 (3.97) & 19.36 (5.51) & 15.15 (4.32) \\
\midrule
\rowcolor{oursbg}GKNO (ours) & \textbf{8.95} (\textbf{1.47}) & \textbf{7.45} (\textbf{1.07}) & \underline{8.49} (\underline{1.23}) & \underline{7.99} (\underline{1.09}) & 8.42 (\underline{0.89}) & 17.13 (\underline{2.06}) & 13.08 (1.93) \\
\bottomrule
\end{tabular}
\end{adjustbox}
\end{table}

All results so far use simulated rooms. To test whether they carry over to real acoustics, we evaluate the same checkpoints, without any fine-tuning, on the test set of RealMAN~\citep{yang2024realman}, which was recorded with a 32-channel array in 17 real scenes, with the direction of the loudspeaker annotated from a camera. We chose it over the LOCATA corpus~\citep{evers2020locata} because it contains planar circular sub-arrays of the kind used in training, whereas the LOCATA arrays are spherical, mounted on a head, or linear, and a linear array cannot distinguish front from back over the full circle. The planar part of the array has three rings of eight microphones (radii 3, 6, and 9\,cm) and a centre microphone, from which we take seven sub-arrays. We use the official noisy recordings of every static-talker utterance, keep the centred 1\,s, and discard windows in which the direct-path reference is active for less than 70\% of the time. This protocol was fixed before any model was run on the data. It leaves 3{,}854 windows, and all methods see exactly the same windows and the same sub-arrays (Table~\ref{tab:real}).

\paragraph{Transfer to real recordings.}
The three strongest methods transfer to real recordings: for \method{}, IPDnet, and SRP-DNN the median error is $0.9$--$2.9^\circ$, and $78$--$92\%$ of the windows are within $10^\circ$. The other learned baselines are far behind on every sub-array (MAE $13$--$31^\circ$, median $2.7$--$6.9^\circ$), as in simulation. The classical methods do comparatively well on these single-talker recordings. SRP-PHAT and NormMUSIC lie between the two groups in MAE ($10.4$--$16.4^\circ$ and $7.5$--$11.7^\circ$) and have low median errors ($0.9$--$2.2^\circ$ and $0.85$--$1.84^\circ$); MUSIC and TOPS are slightly less accurate, and CSSM and WAVES fail on the smaller sub-arrays. \method{} has the lowest median error among the learned methods on six of the seven sub-arrays ($0.89$--$2.06^\circ$). NormMUSIC, which has no learned parameters, has an even lower median error on five sub-arrays (by $0.04$--$0.23^\circ$), a lower MAE than \method{} on three (the 9\,cm ring and the two mixed sub-arrays), and a lower MAE than IPDnet on six. It is thus a strong reference on real recordings, although it is far less accurate than the learned methods in the simulated test sets (Table~\ref{tab:main}). On the five uniform circular sub-arrays \method{} is significantly more accurate than IPDnet (Table~\ref{tab:realdelta}; by $0.9$--$3.1^\circ$) and has the lower error in $59$--$72\%$ of the windows. This includes the 9\,cm ring, which is larger than every training array. \method{} and SRP-DNN are tied on the two 3\,cm rings (differences $-0.28^\circ$ and $-0.32^\circ$, with intervals that include zero). On the other five sub-arrays SRP-DNN has the lower MAE, by $1.1$--$7.1^\circ$; the two mixed sub-arrays, on which the error of \method{} is highest, are analysed in Section~\ref{sec:discussion}.

\begin{table}[pos=htbp]
\centering
\small
\caption{Real two-talker mixtures ($Q{=}360$, $K{=}2$ given).}
\label{tab:real2}
\setlength{\tabcolsep}{4pt}
\begin{adjustbox}{max width=\textwidth}
\begin{tabular}{lccccccc}
\toprule
 & \multicolumn{5}{c}{Uniform circular} & \multicolumn{2}{c}{Mixed} \\
 \cmidrule(lr){2-6}\cmidrule(lr){7-8}
\rowcolor{oursbg}Method & 4 mics, 3\,cm & 8 mics, 3\,cm & 4 mics, 6\,cm & 8 mics, 6\,cm & 8 mics, 9\,cm & 4 mics, 3\,cm + centre & Irregular, 6 mics \\
\midrule
SRP-PHAT & 29.75 (8.22) & 30.34 (3.51) & 17.26 (2.17) & 12.30 (1.44) & 10.55 (\underline{0.94}) & 35.33 (8.37) & 15.84 (\underline{2.24}) \\
MUSIC & 38.21 (12.11) & 37.80 (6.38) & 31.37 (5.18) & 20.65 (1.55) & 14.98 (1.07) & 41.12 (11.45) & 22.71 (3.06) \\
NormMUSIC & 27.53 (4.42) & 25.47 (\underline{2.03}) & 15.64 (1.66) & 13.23 (\textbf{1.06}) & 11.03 (\textbf{0.82}) & 29.45 (4.61) & 15.40 (\textbf{2.12}) \\
\midrule
IPDnet & \underline{13.29} (\underline{2.93}) & \underline{12.41} (2.96) & 11.94 (2.44) & 11.52 (2.28) & 11.37 (1.44) & \textbf{13.44} (\underline{3.19}) & \underline{12.94} (3.05) \\
SRP-DNN & 15.50 (4.49) & 14.30 (3.28) & \textbf{10.69} (\underline{1.63}) & \underline{10.13} (1.29) & \textbf{10.06} (1.08) & \underline{16.26} (5.11) & \textbf{11.73} (2.55) \\
\midrule
\rowcolor{oursbg}GKNO (ours) & \textbf{12.19} (\textbf{1.78}) & \textbf{10.49} (\textbf{1.28}) & \underline{11.02} (\textbf{1.41}) & \textbf{9.65} (\underline{1.09}) & \underline{10.18} (1.01) & 16.88 (\textbf{2.63}) & 13.87 (2.55) \\
\bottomrule
\end{tabular}
\end{adjustbox}
\end{table}

\paragraph{Two real talkers.}
The RealMAN recordings contain one talker each, whereas the models were trained for one or two sources. To test two sources in real acoustics, we add pairs of windows recorded in the same scene by different talkers at least $20^\circ$ apart in azimuth (1{,}500 mixtures, the same for every sub-array). The STFT is linear, so this equals mixing the recordings; each mixture contains two real talkers with real reverberation, and the background noise of the scene twice. Table~\ref{tab:real2} shows a clearer picture than the single-talker case. The classical methods, which did well on one talker, lose much of their accuracy: the MAE of NormMUSIC rises to $11.0$--$29.5^\circ$ and that of SRP-PHAT to $10.6$--$35.3^\circ$, and on the 3\,cm rings their MAE is about twice that of the learned methods or more. \method{} has the lowest MAE on three sub-arrays and the lowest median among the learned methods on six (on the irregular sub-array it is $0.002^\circ$ above SRP-DNN). It is significantly more accurate than IPDnet on all five uniform circular sub-arrays (Table~\ref{tab:realdelta}; $-0.91$ to $-1.91^\circ$, lower error in $62$--$76\%$ of the mixtures) and than SRP-DNN on the two 3\,cm rings ($-3.3$ and $-3.8^\circ$), while on the 6 and 9\,cm rings the bootstrap intervals against SRP-DNN include zero. On the two mixed sub-arrays it is worse than both baselines: by $3.44^\circ$ than IPDnet with the centre microphone, and by $2.15^\circ$ than SRP-DNN on the irregular sub-array (against IPDnet, $+0.93^\circ$ there, the bootstrap interval excludes zero but the Wilcoxon test is not significant). Thus, with two real talkers the learned methods pull clearly ahead of the classical ones; the two mixed sub-arrays are analysed in Section~\ref{sec:discussion}.

\subsection{Cost of Array-Agnostic Training and Resolution-Free Inference}
\label{sec:specialist}

An array-agnostic model is only useful if it does not give up much against a model trained for the array at hand. We therefore ask how much accuracy array-agnostic training costs. We train \method{} and IPDnet on a single array family each, for three of the unseen layouts (Circ-8, Glasses, Rand-5), with the protocol of the universal models and three seeds. The specialist training and validation sets are generated exactly like the main ones (40{,}000 and 2{,}000 scenes, same rooms, speaker pools, and simulator) but with only that array family, and the specialists are evaluated on the same test scenes as the universal models (Table~\ref{tab:specialist}).

\begin{table}[pos=htbp]
\centering
\small
\caption{Universal versus array-specific models.}
\label{tab:specialist}
\begin{tabular}{lcc>{\columncolor{oursbg}}c>{\columncolor{oursbg}}c}
\toprule
 & \multicolumn{2}{c}{IPDnet} & \multicolumn{2}{>{\columncolor{oursbg}}c}{GKNO} \\
\cmidrule(lr){2-3}\cmidrule(lr){4-5}
\rowcolor{oursbg}Test array & universal & specialist & universal & specialist \\
\midrule
Circ-8 & 2.02 & 1.98$\pm$0.09 (1.13) & 1.59 & \textbf{1.49}$\pm$0.04 (\textbf{0.76}) \\
Glasses & 5.12 & 2.89$\pm$0.25 (1.51) & 4.36 & \textbf{2.51}$\pm$0.07 (\textbf{1.01}) \\
Rand-5 & 3.31 & 3.22$\pm$0.23 (1.80) & 3.07 & \textbf{3.01}$\pm$0.20 (\textbf{1.27}) \\
\bottomrule
\end{tabular}
\end{table}

Training on the test layout helps both methods, and by about the same amount. On Circ-8 and Rand-5, which differ from the training family only in the number of microphones, the specialists improve the MAE by at most $0.10^\circ$: on Circ-8 by $0.10^\circ$ for \method{} ($1.59\to1.49^\circ$) and $0.04^\circ$ for IPDnet ($2.02\to1.98^\circ$), and on Rand-5 by $0.06^\circ$ for \method{} ($3.07\to3.01^\circ$) and $0.09^\circ$ for IPDnet ($3.31\to3.22^\circ$). The gain of \method{} on Circ-8 is $2.5$ times the standard deviation of its specialist over seeds ($0.04^\circ$), while the other three gains are within one standard deviation. The array-agnostic model therefore gives up little on layouts of the same type as those it was trained on, and on Circ-8 the universal \method{} is even more accurate than the IPDnet specialist ($1.59^\circ$ against $1.98^\circ$). On Glasses, whose elongated, two-cluster shape is furthest from the training family, the gap is large for both methods: \method{} goes from $4.36^\circ$ to $2.51^\circ$ and IPDnet from $5.12^\circ$ to $2.89^\circ$. Training on this layout thus removes $42\%$ of the error of \method{} and $44\%$ of that of IPDnet. The comparison does not separate the effect of the layout from that of the amount of matched training data.

In absolute terms the gap of \method{} is smaller than that of IPDnet ($1.85^\circ$ against $2.23^\circ$), and in relative terms it is similar ($42\%$ against $44\%$). The representation of \method{} thus does not transfer markedly better than that of IPDnet to this layout: its lower error as a universal model goes together with a lower error as a specialist. \method{} is also the more accurate method when both are trained for the target layout. Its mean error is lower on all three layouts, by more than the seed spread on Circ-8 and Glasses ($1.49^\circ$ against $1.98^\circ$ and $2.51^\circ$ against $2.89^\circ$) but not on Rand-5 ($3.01^\circ$ against $3.22^\circ$), and its median error is lower on all three ($0.76^\circ$ against $1.13^\circ$ on Circ-8, $1.01^\circ$ against $1.51^\circ$ on Glasses, and $1.27^\circ$ against $1.80^\circ$ on Rand-5). At $Q{=}360$ its Glasses specialist improves further to $2.42\pm0.02^\circ$, while that of IPDnet stays at $2.90\pm0.21^\circ$.

\paragraph{Transfer from a single layout.}
The specialists also show how far each method transfers when it has seen only one layout. Table~\ref{tab:transfer} evaluates them on all the other test sets, i.e., the in-distribution test set and the eight unseen layouts they were not trained on. On the seven sets with at least four microphones, \method{} transfers better than IPDnet from two of the three training layouts. Trained on the glasses frame alone, it has the lower error on all seven sets for every seed, with a mean of $2.85^\circ$ against $4.73^\circ$. Trained on the random 5-microphone layouts alone, it has the lower mean error ($2.59^\circ$ against $2.96^\circ$) and is better on five of the seven sets; it is less accurate on the glasses frame ($5.26^\circ$ against $4.54^\circ$) and on par in-distribution ($3.08^\circ$ against $3.07^\circ$). Such a model comes within $0.3^\circ$ of the universal one on the training family ($3.08^\circ$ in-distribution, against $2.78^\circ$). Trained on the 8-microphone circle alone, neither method transfers to irregular layouts: both exceed $6^\circ$ on average, the mean error of \method{} varies strongly across seeds ($5.40$--$7.40^\circ$), and each method is better on some of the seven sets. A single regular shape does not cover enough pair geometries for either method. On the two 3-microphone sets \method{} transfers worse than IPDnet from the random and glasses layouts, as the universal model does.

\begin{table}[pos=htbp]
\centering
\small
\caption{Transfer from a single training layout to the other test sets ($Q{=}360$).}
\label{tab:transfer}
\begin{tabular}{lc>{\columncolor{oursbg}}cc>{\columncolor{oursbg}}c}
\toprule
 & \multicolumn{2}{c}{$\ge4$ microphones (7 sets)} & \multicolumn{2}{c}{3 microphones (2 sets)} \\
\cmidrule(lr){2-3}\cmidrule(lr){4-5}
\rowcolor{oursbg}Trained on & IPDnet & \multicolumn{1}{c}{GKNO} & IPDnet & \multicolumn{1}{c}{GKNO} \\
\midrule
Rand-5 only  & 2.96$\pm$0.19 & \textbf{2.59}$\pm$0.16 & \textbf{5.00}$\pm$0.55 & 10.26$\pm$0.80 \\
Glasses only & 4.73$\pm$0.23 & \textbf{2.85}$\pm$0.06 & \textbf{8.14}$\pm$0.40 & 11.83$\pm$0.74 \\
Circ-8 only  & \textbf{6.36}$\pm$0.24 & 6.60$\pm$1.06 & 23.84$\pm$3.71 & \textbf{23.58}$\pm$3.56 \\
\bottomrule
\end{tabular}
\end{table}

\label{sec:complexity}

\begin{figure}[pos=htbp]
\centering
\includegraphics[width=\textwidth]{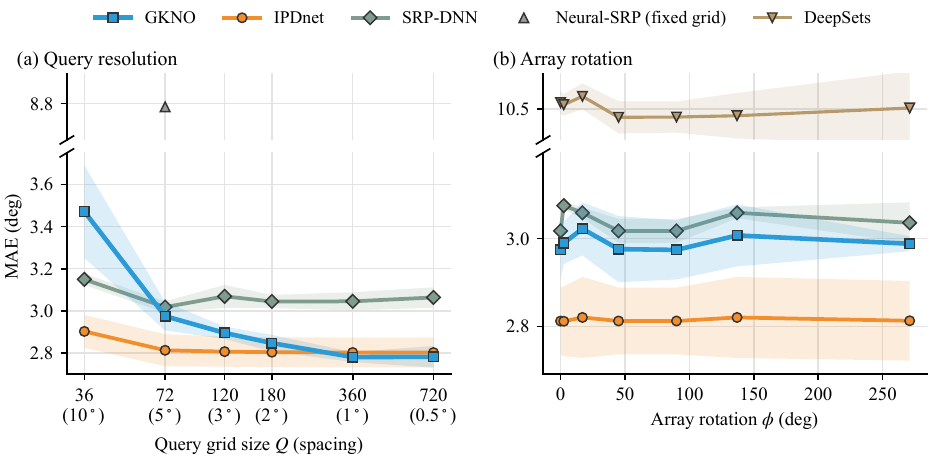}
\caption{In-distribution MAE (a) versus the number of query directions $Q$ and (b) when the array and all sources are rotated by $\phi$.}
\label{fig:qsweep}
\end{figure}
\begin{table}[pos=htbp]
\centering
\small
\caption{MAE and latency (ms, $M{=}6$) versus $Q$.}
\label{tab:qsweep}
\begin{tabular}{llcccccc}
\toprule
\rowcolor{oursbg}& $Q$ & 36 & 72 & 120 & 180 & 360 & 720 \\
\midrule
\multirow{3}{*}{MAE}
 & IPDnet  & \textbf{2.90} & \textbf{2.81} & \textbf{2.81} & \textbf{2.80} & \underline{2.80} & \underline{2.80} \\
 & SRP-DNN & \underline{3.15} & 3.02 & 3.07 & 3.04 & 3.04 & 3.06 \\
  & \cellcolor{oursbg}GKNO & \cellcolor{oursbg}3.47 & \cellcolor{oursbg}\underline{2.97} & \cellcolor{oursbg}\underline{2.89} & \cellcolor{oursbg}\underline{2.85} & \cellcolor{oursbg}\textbf{2.78} & \cellcolor{oursbg}\textbf{2.78} \\
\midrule
\multirow{3}{*}{Latency}
 & IPDnet  & 4.4 & 4.4 & 4.4 & 4.4 & 4.4 & 4.4 \\
 & SRP-DNN & 2.4 & 2.4 & 2.4 & 2.4 & 2.4 & 2.4 \\
  & \cellcolor{oursbg}GKNO & \cellcolor{oursbg}11.6 & \cellcolor{oursbg}11.6 & \cellcolor{oursbg}11.6 & \cellcolor{oursbg}11.6 & \cellcolor{oursbg}13.2 & \cellcolor{oursbg}26.6 \\
\bottomrule
\end{tabular}
\end{table}

\paragraph{Query resolution.}
We also examine what resolution-free inference costs. As shown in Fig.~\ref{fig:qsweep}(a) and Table~\ref{tab:qsweep}, the same trained \method{} can output directions at any resolution. Its error decreases monotonically from $Q{=}36$ to $Q{=}360$ ($3.47\to2.78^\circ$), including resolutions finer than the training grid, and saturates at $Q{=}720$. IPDnet and SRP-DNN predict phase differences, from which the directions are found by a search over the $Q$ grid directions followed by parabolic refinement, so their error is nearly flat in $Q$. The pair and frame stages of \method{} are evaluated once per query direction, so its FLOPs grow linearly with $Q$. On the GPU used here the latency is nevertheless constant up to $Q{=}180$, where the computation is not yet the bottleneck, and doubles from $Q{=}360$ to $720$. The error of \method{} also stays within $2.97$--$3.02^\circ$ when the array and the sources are rotated together (Fig.~\ref{fig:qsweep}(b); Appendix~\ref{app:rotation}).

\begin{table}[pos=htbp]
\centering
\small
\caption{Inference cost for one 1-s clip ($Q{=}360$).}
\label{tab:complexity}
\setlength{\tabcolsep}{4pt}
\begin{tabular}{lccccccccc}
\toprule
 & Params & \multicolumn{3}{c}{GFLOPs} & \multicolumn{3}{c}{Latency (ms)} & \multicolumn{2}{c}{Memory (MiB)} \\
 \cmidrule(lr){3-5}\cmidrule(lr){6-8}\cmidrule(lr){9-10}
\rowcolor{oursbg}& & $M{=}4$ & $M{=}8$ & $M{=}16$ & $M{=}4$ & $M{=}8$ & $M{=}16$ & $M{=}8$ & $M{=}16$ \\
\midrule
IPDnet  & 0.77M & 31.8 & 74.1  & 159  & 3.6  & 6.8  & 13.0  & 599 & 1250 \\
SRP-DNN & 0.86M & 13.5 & 63.1  & 270  & 2.5  & 2.7  & 7.9   & 292 & 1209 \\
\rowcolor{oursbg}GKNO    & 0.91M & 75.2 & 361.3 & 1734 & 12.1 & 23.4 & 118.7 & 295 & 1210 \\
\bottomrule
\end{tabular}
\end{table}
\paragraph{Cost.}
Beyond accuracy, we also examine the computational cost of the operator. \method{} has a similar number of parameters to the baselines but is more expensive to run (Table~\ref{tab:complexity}; batch 1, bf16, median of 50 runs on an NVIDIA RTX PRO 6000 Blackwell, with the Circ-16 array for $M{=}16$). Its network is evaluated for every pair, frame, and query direction, so its FLOPs grow roughly in proportion to the number of pairs, and slightly faster at large $M$ because of the attention across pairs: from $37.5$ GFLOPs at $M{=}3$ to $361$ at $M{=}8$ and $1.73$ TFLOPs at $M{=}16$, against $74$ and $159$ GFLOPs for IPDnet. Up to $M{=}8$ its latency is $12$--$23$\,ms per second of audio, about $3$--$3.5\times$ that of IPDnet and about $40\times$ faster than real time, and at $M{=}8$ its peak memory is half that of IPDnet. With 12 and 16 microphones (66 and 120 pairs) the latency rises to $66$ and $119$\,ms, $7$ and $9\times$ that of IPDnet. It is still $8\times$ faster than real time and uses about the same memory as the baselines. Querying at $Q{=}120$ instead of $360$ (MAE $2.89^\circ$) reduces the FLOPs by a factor of three, although at $M{=}6$ the measured latency changes little ($11.6$ against $13.2$\,ms), and for large arrays the attention could be restricted to a subset of pairs. On a CPU (Intel Xeon w9-3595X, 8 threads, fp32, batch 1, $Q{=}360$), one second of audio takes $186$\,ms with $M{=}4$ and $810$\,ms with $M{=}6$, against $205$ and $372$\,ms for IPDnet and $30$ and $112$\,ms for SRP-DNN. With four microphones \method{} is thus as fast as IPDnet on a CPU, but with six it is about twice as slow and only just faster than real time.

\subsection{Ablation Study}
\label{sec:res-ablation}

Finally, we ask which components of \method{} are responsible for its accuracy and for its transfer to unseen arrays. We first trace the development of the model, with each change trained identically, and then remove one component at a time from the final model.

\begin{table*}[pos=htbp]
\centering
\small
\caption{Development path of GKNO. Rows (1)--(3) build on A2.}
\label{tab:ablation}
\setlength{\tabcolsep}{4pt}
\begin{adjustbox}{max width=\textwidth}
\begin{tabular}{lrcccccccc}
\toprule
Variant & Params & MAE & MAE$_{K=2}$ & Median & OOD & Rand-3 & Glasses & $\sigma{=}5$\,mm & Drop 1 \\
\midrule
A1: uniform temporal mean & 0.76M & 4.55{\scriptsize$\pm$0.17} & 5.75{\scriptsize$\pm$0.26} & 1.49{\scriptsize$\pm$0.02} & 4.92{\scriptsize$\pm$0.07} & 11.89{\scriptsize$\pm$0.05} & 6.14{\scriptsize$\pm$0.16} & 9.26{\scriptsize$\pm$0.13} & 6.72{\scriptsize$\pm$0.18} \\
A2: + learned frame weights & 0.76M & 3.62{\scriptsize$\pm$0.24} & 4.55{\scriptsize$\pm$0.39} & 1.33{\scriptsize$\pm$0.06} & 3.99{\scriptsize$\pm$0.23} & 10.49{\scriptsize$\pm$0.56} & 5.47{\scriptsize$\pm$0.47} & 8.11{\scriptsize$\pm$0.29} & 5.60{\scriptsize$\pm$0.28} \\
A2, decode exclusion 8$^\circ$ only & 0.76M & 3.62{\scriptsize$\pm$0.21} & 4.56{\scriptsize$\pm$0.33} & 1.33{\scriptsize$\pm$0.06} & 3.98{\scriptsize$\pm$0.25} & 10.48{\scriptsize$\pm$0.60} & \underline{5.41{\scriptsize$\pm$0.54}} & 8.11{\scriptsize$\pm$0.25} & 5.57{\scriptsize$\pm$0.32} \\
(1) sharp target $\sigma{=}4^\circ$, $Q_{\mathrm{tr}}{=}120$ & 0.76M & \underline{3.31{\scriptsize$\pm$0.12}} & \underline{4.09{\scriptsize$\pm$0.16}} & \underline{1.25{\scriptsize$\pm$0.02}} & \underline{3.92{\scriptsize$\pm$0.05}} & 10.99{\scriptsize$\pm$0.37} & 5.43{\scriptsize$\pm$0.40} & 7.76{\scriptsize$\pm$0.22} & 5.54{\scriptsize$\pm$0.19} \\
(1)+(2) pair front end + DP-IPD loss & 0.94M & 3.58{\scriptsize$\pm$0.16} & 4.43{\scriptsize$\pm$0.27} & 1.49{\scriptsize$\pm$0.04} & 4.92{\scriptsize$\pm$0.38} & 10.52{\scriptsize$\pm$0.51} & 11.74{\scriptsize$\pm$3.32} & \textbf{7.00{\scriptsize$\pm$0.38}} & 5.26{\scriptsize$\pm$0.38} \\
(1)+(2)+(3) + pair attention & 1.09M & 3.39{\scriptsize$\pm$0.11} & 4.15{\scriptsize$\pm$0.15} & 1.44{\scriptsize$\pm$0.04} & 4.81{\scriptsize$\pm$0.48} & \underline{9.72{\scriptsize$\pm$0.52}} & 13.22{\scriptsize$\pm$3.14} & \underline{7.02{\scriptsize$\pm$0.16}} & \underline{5.05{\scriptsize$\pm$0.23}} \\
(1)+(3) pair attention, no front end & 0.91M & \textbf{2.97{\scriptsize$\pm$0.08}} & \textbf{3.68{\scriptsize$\pm$0.12}} & \textbf{1.15{\scriptsize$\pm$0.03}} & \textbf{3.42{\scriptsize$\pm$0.13}} & \textbf{9.67{\scriptsize$\pm$0.53}} & \textbf{4.36{\scriptsize$\pm$0.26}} & 7.15{\scriptsize$\pm$0.10} & \textbf{4.74{\scriptsize$\pm$0.15}} \\
\bottomrule
\end{tabular}
\end{adjustbox}
\end{table*}

\qpart{How Does Each Design Step Change the Accuracy?}
Table~\ref{tab:ablation} traces the model from a uniform temporal mean (A1) to the final \method{}. The direction-conditioned frame weights in Eq.~\eqref{eq:temporal} reduce the MAE from $4.55^\circ$ to $3.62^\circ$. Relaxing only the peak exclusion of the decoder to $8^\circ$ has no effect ($3.62^\circ$), so the merged peaks are produced by the wide training target and not by the decoder. Training with the sharp target lowers the MAE to $3.31^\circ$, mainly for $K{=}2$ ($4.55\to4.09^\circ$), with the same number of parameters. Inter-pair attention in Eq.~\eqref{eq:attn} gives a further gain: the MAE decreases from $3.31^\circ$ to $2.97^\circ$, the OOD mean from $3.92^\circ$ to $3.42^\circ$, the Glasses error from $5.43^\circ$ to $4.36^\circ$, and the median from $1.25^\circ$ to $1.15^\circ$. This is consistent with the motivation of Section~\ref{sec:gkno}, that judging the reliability of a pair requires comparing it with the other pairs. One variant was discarded. A per-pair recurrent front end, supervised with the direct-path IPD, improves robustness to coordinate errors (at 5\,mm: $7.76\to7.00^\circ$) but hurts unseen layouts badly (Glasses: $5.43\to11.74^\circ$; OOD mean: $3.92\to4.92^\circ$). Adding the attention on top of the front end does not repair this (Glasses $13.22^\circ$, OOD mean $4.81^\circ$). It appears to learn phase statistics specific to the training layouts, which defeats the purpose of the geometry-independent representation, so the final model does not use it.

\begin{table*}[pos=htbp]
\centering
\small
\caption{Leave-one-out ablation of the final model.}
\label{tab:loo}
\setlength{\tabcolsep}{4pt}
\begin{adjustbox}{max width=\textwidth}
\begin{tabular}{lrccccccccc}
\toprule
\rowcolor{oursbg}Variant & Params & MAE & MAE$_{Q=360}$ & MAE$_{K=2}$ & Median & OOD & Rand-3 & Glasses & $\sigma{=}5$\,mm & Drop 1 \\
\midrule
w/o pair attention & 0.76M & 3.31{\scriptsize$\pm$0.12} & 3.19{\scriptsize$\pm$0.11} & 4.09{\scriptsize$\pm$0.16} & 1.25{\scriptsize$\pm$0.02} & 3.92{\scriptsize$\pm$0.05} & 10.99{\scriptsize$\pm$0.37} & 5.43{\scriptsize$\pm$0.40} & 7.76{\scriptsize$\pm$0.22} & 5.54{\scriptsize$\pm$0.19} \\
w/o sharp target ($\sigma{=}8^\circ$, $Q_{\mathrm{tr}}{=}72$) & 0.91M & 3.23{\scriptsize$\pm$0.17} & \underline{2.86{\scriptsize$\pm$0.08}} & 4.03{\scriptsize$\pm$0.25} & 1.23{\scriptsize$\pm$0.02} & 3.69{\scriptsize$\pm$0.07} & 9.87{\scriptsize$\pm$0.31} & 4.91{\scriptsize$\pm$0.13} & 7.41{\scriptsize$\pm$0.21} & \textbf{4.72{\scriptsize$\pm$0.18}} \\
w/o learned frame weights (uniform mean) & 0.91M & 3.16{\scriptsize$\pm$0.23} & 3.03{\scriptsize$\pm$0.15} & 3.88{\scriptsize$\pm$0.33} & 1.21{\scriptsize$\pm$0.04} & 3.94{\scriptsize$\pm$0.08} & 10.59{\scriptsize$\pm$0.56} & 5.71{\scriptsize$\pm$0.29} & 7.70{\scriptsize$\pm$0.13} & 5.21{\scriptsize$\pm$0.34} \\
w/o azimuth FNO (pointwise layers) & 0.33M & 3.89{\scriptsize$\pm$0.17} & 4.70{\scriptsize$\pm$0.18} & 4.90{\scriptsize$\pm$0.17} & 1.25{\scriptsize$\pm$0.02} & 4.01{\scriptsize$\pm$0.05} & 11.56{\scriptsize$\pm$0.27} & 4.61{\scriptsize$\pm$0.22} & 9.89{\scriptsize$\pm$0.71} & 6.36{\scriptsize$\pm$0.24} \\
w/o geometry descriptor $\bm g_p(\theta)$ & 0.91M & \underline{3.08{\scriptsize$\pm$0.12}} & 2.92{\scriptsize$\pm$0.10} & \underline{3.83{\scriptsize$\pm$0.15}} & \underline{1.20{\scriptsize$\pm$0.01}} & \underline{3.53{\scriptsize$\pm$0.21}} & \textbf{9.40{\scriptsize$\pm$0.33}} & 4.94{\scriptsize$\pm$0.58} & \underline{7.20{\scriptsize$\pm$0.09}} & 5.00{\scriptsize$\pm$0.19} \\
w/o physical steering (learned alignment) & 0.91M & 3.49{\scriptsize$\pm$0.07} & 3.36{\scriptsize$\pm$0.10} & 4.34{\scriptsize$\pm$0.09} & 1.39{\scriptsize$\pm$0.02} & 4.35{\scriptsize$\pm$0.20} & 11.09{\scriptsize$\pm$0.97} & 8.38{\scriptsize$\pm$0.28} & 7.35{\scriptsize$\pm$0.20} & 5.68{\scriptsize$\pm$0.57} \\
w/o rotation / sign-flip augmentation & 0.91M & 3.25{\scriptsize$\pm$0.03} & 3.23{\scriptsize$\pm$0.03} & 4.02{\scriptsize$\pm$0.07} & 1.22{\scriptsize$\pm$0.02} & 3.59{\scriptsize$\pm$0.12} & 9.82{\scriptsize$\pm$0.72} & \underline{4.60{\scriptsize$\pm$0.16}} & 7.40{\scriptsize$\pm$0.38} & 5.19{\scriptsize$\pm$0.36} \\
\midrule
\rowcolor{oursbg}GKNO (full) & 0.91M & \textbf{2.97{\scriptsize$\pm$0.08}} & \textbf{2.78{\scriptsize$\pm$0.03}} & \textbf{3.68{\scriptsize$\pm$0.12}} & \textbf{1.15{\scriptsize$\pm$0.03}} & \textbf{3.42{\scriptsize$\pm$0.13}} & \underline{9.67{\scriptsize$\pm$0.53}} & \textbf{4.36{\scriptsize$\pm$0.26}} & \textbf{7.15{\scriptsize$\pm$0.10}} & \underline{4.74{\scriptsize$\pm$0.15}} \\
\bottomrule
\end{tabular}
\end{adjustbox}
\end{table*}

\qpart{What Happens When One Component Is Removed?}
Table~\ref{tab:loo} removes one component at a time from the final model, with everything else unchanged (three seeds each). Every component helps on average, but they help in different places. Replacing the spectral layers of the azimuth FNO by pointwise layers is the most harmful change for in-distribution accuracy ($2.97\to3.89^\circ$). It also removes resolution-freeness in practice: on the $1^\circ$ grid the MAE \emph{rises} to $4.70^\circ$, whereas the full model improves to $2.78^\circ$. Without coupling between directions, every value of the field is computed independently, and a plausible reason for the rise is that a finer grid exposes more spurious local maxima. Replacing the parameter-free steering kernel by a learned alignment gives the largest loss on unseen arrays (OOD mean $3.42\to4.35^\circ$, Glasses $4.36\to8.38^\circ$) and the worst median ($1.39^\circ$). Thus, placing the propagation physics in a fixed kernel is what carries the model to new geometries. The pair attention and the frame weights mainly matter out of distribution: without attention the OOD mean is $3.92^\circ$, and with a uniform temporal mean it is $3.94^\circ$, with the Glasses error rising to $5.4$--$5.7^\circ$.

The training choices have smaller effects. The wide target ($\sigma{=}8^\circ$) costs $0.26^\circ$ in-distribution and mostly affects two-source scenes ($K{=}2$: $3.68\to4.03^\circ$). Removing the rotation and sign-flip augmentation costs a similar amount ($3.25^\circ$). Without augmentation the error no longer improves on the $1^\circ$ grid ($3.23^\circ$), even though the model is still exactly equivariant on grid multiples by construction. Removing the geometry descriptor $\bm g_p(\theta)$ has the smallest effect ($3.08^\circ$), and it slightly improves the three-microphone random array (Rand-3: $9.40^\circ$ against $9.67^\circ$). The steering kernel already encodes most of the geometry, and the descriptor mainly helps on the Glasses layout ($4.94\to4.36^\circ$).

\qpart{What Does the Operator Formulation Provide?}
\label{sec:operator}
Beyond individual components, we ask which capabilities follow from formulating localization as operator learning. First, the operator does not depend on the discretization. Trained on a grid of 120 directions, it can be queried on any other, and its error decreases monotonically with the resolution up to a grid three times finer than the training grid, where it saturates (Section~\ref{sec:complexity}). This behaviour depends on the Fourier layers: with pointwise layers instead, the error on the finer grid rises to $4.70^\circ$ (Table~\ref{tab:loo}). On the input side, the model was trained with at most 15 microphone pairs and 61 frames, and its error keeps decreasing up to 120 pairs and 249 frames (Section~\ref{sec:b123}). The learned baselines also accept any number of microphones, because they receive pairwise features or SRP maps, but Neural-SRP, Cross3D, IcoDOA, DeepSets, and the Set Transformer output a fixed grid of 72 directions, and none of the temporal baselines benefits from longer signals as \method{} does (Table~\ref{tab:b123}). Second, the output is a field on the circle and not a fixed number of estimates, so the number of sources is a choice of the decoder: trained with one or two sources, the model localizes three with a median error of $1.65^\circ$ (Appendix~\ref{app:k3}).

Third, the operator framework alone is not enough. DeepONet, DeepSets, and the Set Transformer are also discretization-invariant models over the set of microphone pairs and receive the same pair features and coordinates, yet their in-distribution MAE is $10.6$--$12.1^\circ$, about four times that of \method{} (Table~\ref{tab:main}). The difference is the kernel: with the physical kernel, the learned stages operate on features that mean the same on every array, whereas without it the mapping from phase and geometry to direction has to be learned. Within \method{}, replacing the physical kernel by a learned alignment costs $0.52^\circ$ in-distribution and $0.93^\circ$ on unseen arrays (Table~\ref{tab:loo}). Thus, the advantage of \method{} comes from an operator whose kernel is given by the physics, and not from the operator framework as such.

\section{Discussion}
\label{sec:discussion}

\method{} is at its best at moderate and high SNR, with five or more microphones, and on unseen geometries. IPDnet and SRP-DNN are more accurate at low SNR, in diffuse noise, and with three microphones (Section~\ref{sec:conditions}). The PHAT weighting removes the magnitude and gives every frequency equal weight, so noise-dominated bins enter the pair integral with full weight; this points to pair features that keep magnitude information, and to training with smaller arrays. In addition, the network is evaluated for every pair, frame, and query direction, which makes \method{} about three times slower than IPDnet with up to eight microphones (Section~\ref{sec:complexity}); sparse attention over pairs is a natural way to reduce this cost.

On the real recordings, two of the seven sub-arrays behave differently from the others: with the centre microphone added to the 4-microphone ring, and on the irregular sub-array, the MAE of \method{} is $17.13^\circ$ and $13.08^\circ$, although its median error stays low. These are the only sub-arrays that combine microphones from different rings or the centre. In simulated copies of the same layouts \method{} does not show this behaviour (Appendix~\ref{app:reallayouts}), so the shape of the layouts is not the cause. We traced a large part of the difference to the recordings. In twelve of the seventeen scenes, the time offset of the centre channel relative to the ring, estimated without the labels, switches between values one sample at 48\,kHz apart every one to two seconds. Adding the centre microphone changes the error of \method{} by $1.4^\circ$ in the five scenes with a stable centre channel and by $10.5^\circ$ in the other twelve, and realigning the centre channel by whole samples lowers the error from $17.13^\circ$ to $13.14^\circ$. A kernel that aligns phases exactly relies on accurate positions and timing, and channel synchronization should be verified before such sub-arrays are used.

\section{Conclusion}
\label{sec:conclusion}

We studied whether known propagation physics can make one learned localizer work across microphone arrays. Casting multi-source DOA estimation as operator learning, \method{} places the far-field delay in a parameter-free kernel and learns only the aggregation over pairs, frames, and directions. A single model trained on 4- and 6-microphone arrays achieved state-of-the-art performance and generalized well to unseen geometries. In the main experiments the number of sources is given. Without retraining, it handled signals from $0.25$ to $4$\,s, up to 16 microphones, three sources, and query grids finer than in training, and it transferred to real recordings with one talker and to mixtures of two recorded talkers. Ablations traced the transfer to the physical kernel, and set and operator networks without it were about four times less accurate. Compared with layout-specific models, it gave up little on layouts of the training type.

The conditions under which the model is less accurate, and a timing misalignment between channel groups of the real recordings, are analysed in Section~\ref{sec:discussion}. Future work will explore magnitude-aware pair features, training with fewer microphones, more sources, and geometry and timing uncertainty, sparse attention over pairs, and an extension of the field from $\Sph$ to the sphere for elevation.

\section*{CRediT authorship contribution statement}
\textbf{Mingchen Wang:} Conceptualization, Methodology, Software, Formal analysis, Investigation, Visualization, Writing -- original draft.
\textbf{Bo Zhang:} Conceptualization, Methodology, Software, Formal analysis, Investigation, Visualization, Writing -- original draft.
\textbf{Zhiyuan Fu:} Conceptualization, Methodology, Software, Formal analysis, Investigation, Visualization, Writing -- original draft.
\textbf{Shuo Zhang:} Conceptualization, Methodology, Software, Resources, Supervision, Project administration, Writing -- review \& editing.

\section*{Declaration of competing interest}
The authors declare that they have no known competing financial interests or personal relationships that could have appeared to influence the work reported in this paper.

\section*{Data availability}
The simulated data were generated from LibriSpeech, which is publicly available at \url{https://www.openslr.org/12}, with the pyroomacoustics simulator. RealMAN is publicly available at \url{https://github.com/Audio-WestlakeU/RealMAN}. The code of \method{} is available at \url{https://github.com/ShuoZHANG-BOT/GKNO}. The configuration files and the trained models will be made available on publication.

\bibliographystyle{cas-model2-names}
\bibliography{refs}

\appendix

\section{Proof of Proposition~\ref{prop:props}}
\label{app:proof}

\begin{pf}
(a) The pairs enter only through the attention \eqref{eq:attn}, which is permutation
equivariant and defined for any number of tokens, and the mean \eqref{eq:pairmean}, which is
permutation invariant; for $M\ge2$ the pair set is not empty. All later stages act on
$\bm z_t(\theta)$.\par
(b) By (a), the relabeling can only act through the reversed pairs. If $\psi\circ\mathcal J=\psi$,
\eqref{eq:reversal} leaves $\bm h_{p,t}(\theta)$ unchanged for each reversed pair, so the set of
pair features, and hence the output, is unchanged.\par
(c) Rotating the array maps $\bm d_p\mapsto\bm R_\phi\bm d_p$ and leaves $C_p$ unchanged. Since
$(\bm R_\phi\bm d_p)^\top\bm u(\theta+\phi)=\bm d_p^\top\bm u(\theta)$ and
$\|\bm R_\phi\bm d_p\|=\|\bm d_p\|$, the kernel and the descriptor of the rotated array at
$\theta+\phi$ equal those of the original array at $\theta$, so the lift inputs, and by (a)
the features $\bm z_t$ and $\bm z$, coincide point by point between the two grids. The Fourier layers
\eqref{eq:fno} act on the sequence of grid values through the discrete Fourier transform and
pointwise maps, which do not depend on the absolute angle of the grid, and the decoder is pointwise.
Both grids therefore give the same sequence of logits.\par
(d) The kernel, the descriptor, the lift, the attention, and the temporal weights are evaluated
separately for each $\theta$, and the spectral weights $\bm A^{(l)}$ are indexed by Fourier mode,
not by grid point; on a grid with fewer than $N$ modes the highest modes are dropped.
\end{pf}

\section{Additional Experimental Results}
\label{app:additional-results}

This appendix provides additional analyses of rotation equivariance, of the internal quantities of the model, of scenes with three sources, of the frequency-weighting extension, and of the sensitivity to hyper-parameters. Unless stated otherwise, numbers are on the in-distribution test set, averaged over three seeds; the hyper-parameter sweep (Table~\ref{tab:sens}) uses one seed.

\subsection{Rotation Equivariance}
\label{app:rotation}

To verify property (P3) empirically, we rotate every scene (microphone coordinates and source azimuths) by $\phi\in\{0, 2.5, 17, 45, 90, 137, 271\}^\circ$ and evaluate the trained models without changes (Fig.~\ref{fig:qsweep}(b)). The query grid is kept fixed. For rotations by multiples of the grid spacing, Proposition~\ref{prop:props}(c) predicts that the logit field is exactly shifted; for the other angles it predicts exact equivariance only on a rotated grid, so on the fixed grid the field is sampled at different directions and only the decoded azimuths can be compared. In fp32 the largest difference between the field of the rotated scene and the shifted original field is $0.06$--$0.17$, for logits of magnitude up to about $490$ (relative $3\times10^{-4}$), that is, equal up to floating-point error. Such large magnitudes occur far from the sources, where the logits are strongly negative; the decoder uses only the positions of the maxima. At the level of the localization error, \method{} varies between $2.97^\circ$ and $3.02^\circ$ over all angles, within the seed spread. IPDnet ($2.81$--$2.82^\circ$) and SRP-DNN ($3.02$--$3.08^\circ$) are similarly stable, as they have learned approximate invariance from rotation augmentation and random training geometries. The benefit of exact equivariance is therefore not a lower error under rotation, but that it holds by construction, without depending on the training distribution.

\subsection{Internal Quantities of the Model}
\label{app:visualize}

\begin{figure}[pos=htbp]
\centering
\includegraphics[width=.85\textwidth]{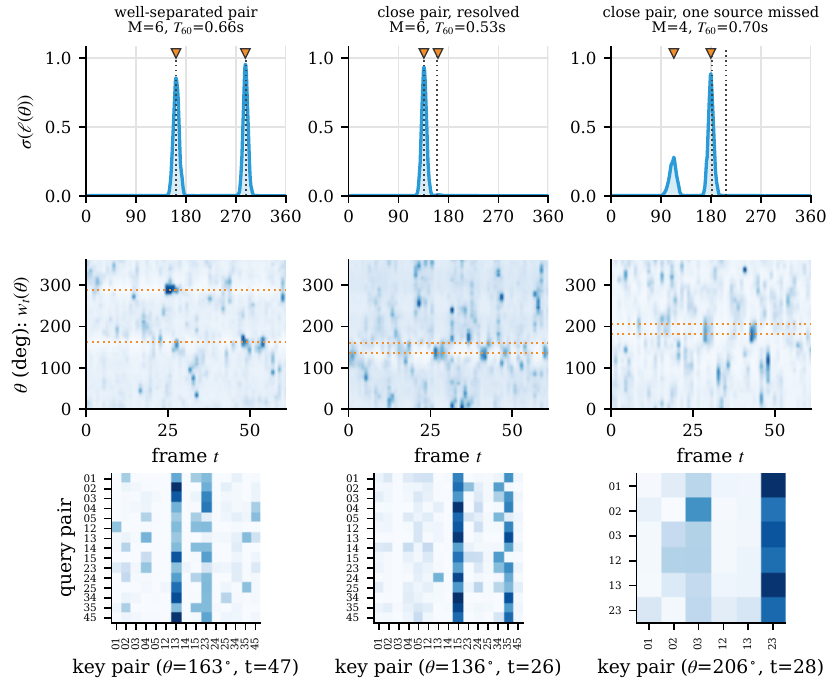}
\caption{Three test scenes. Top: predicted field (blue), ground truth (dotted), and estimates (triangles). Middle: frame weights $w_t(\theta)$. Bottom: pair attention at a true direction.}
\label{fig:visualize}
\end{figure}

Fig.~\ref{fig:visualize} shows the predicted field, the frame weights, and the inter-pair attention for three test scenes. For a well-separated pair of sources ($126^\circ$ apart, $M{=}6$), the field has two narrow peaks at the true directions (errors $0.4^\circ$ and $1.6^\circ$). The frame weights are concentrated on a few frames along each true direction, which are the frames dominated by that talker. For a close pair ($23^\circ$, SNR $12.5$\,dB), the field has one dominant peak and a weak secondary response, and with $K$ known the decoder recovers both sources ($0.5^\circ$ and $1.8^\circ$). Close pairs are thus at the limit of the resolution of the field, which motivates the sharp target. In the third scene ($25^\circ$, $M{=}4$, $T_{60}{=}0.70$\,s, SNR $10.5$\,dB), the model fails: the field finds one source and places a spurious second peak at $114^\circ$. This scene combines the three conditions identified as weaknesses in Section~\ref{sec:conditions}. The attention maps are dominated by a few key pairs shared by all queries (the mean attention entropy is $1.5$ against $2.7$ for uniform attention, $M{=}6$). The model thus weights the pairs very unequally; the maps alone do not show that the pairs it selects are the more reliable ones.

\subsection{Decoding More Sources than Seen in Training}
\label{app:k3}

\begin{table}[pos=htbp]
\centering
\small
\caption{Results on \texttt{test\_k123} with the number of sources given.}
\label{tab:k3}
\begin{tabular}{lccccc}
\toprule
\rowcolor{oursbg}& $K{=}1$ MAE & $K{=}2$ MAE & $K{=}3$ MAE & $K{=}3$ median & $K{=}3$ Acc@10$^\circ$ \\
\midrule
IPDnet  & 1.92 & \underline{3.30} & -- & -- & -- \\
SRP-DNN & \textbf{1.27} & 3.99 & 11.67 & 3.02 & 77.5\% \\
\rowcolor{oursbg}GKNO    & \underline{1.55} & \textbf{3.25} & \textbf{8.82} & \textbf{1.65} & \textbf{83.7\%} \\
\bottomrule
\end{tabular}
\end{table}

\begin{table}[pos=htbp]
\centering
\small
\caption{Unknown source count on \texttt{test\_k123}: count accuracy per $K$ and detection metrics (within $10^\circ$).}
\label{tab:count}
\begin{tabular}{lcccccc}
\toprule
\rowcolor{oursbg}& $K{=}1$ & $K{=}2$ & $K{=}3$ & $K\le2$ & Prec./Rec. & F1 \\
\midrule
SRP-DNN & \textbf{99.8\%} & \underline{91.4\%} & \textbf{42.0\%} & \underline{95.6\%} & 0.93/\underline{0.83} & \underline{0.88} \\
IPDnet  & \underline{99.0\%} & \textbf{96.5\%} & 0.0\% & \textbf{97.8\%} & \underline{0.95}/0.78 & 0.86 \\
\rowcolor{oursbg}GKNO    & 96.3\% & 90.7\% & \underline{41.3\%} & 93.5\% & \textbf{0.97}/\textbf{0.86} & \textbf{0.91} \\
\bottomrule
\end{tabular}
\end{table}

Because \method{} outputs a field rather than a fixed number of tracks, it can be decoded for any number of sources. We generated a test set with one, two, and three sources (500 scenes each) on the training arrays, and no model was trained with three sources (Table~\ref{tab:k3}). IPDnet has two output tracks and cannot return three sources.

\paragraph{Known source count.}
With three sources \method{} reaches a median error of $1.65^\circ$ and finds $83.7\%$ of the sources within $10^\circ$, ahead of SRP-DNN ($3.02^\circ$, $77.5\%$). The architecture of IPDnet is limited to two sources.

\paragraph{Unknown source count.}
Every method gives a score to each candidate direction: the field value at its separated peaks for \method{}, the projection ratio of each detection for SRP-DNN, and the projection ratio of each track (the official activity score) for IPDnet. The estimate of $K$ is the number of scores above a threshold chosen on validation data ($K\in\{1,2\}$). Table~\ref{tab:count} shows that no method counts reliably beyond the training range. IPDnet counts one- and two-source scenes best ($97.8\%$) but cannot report a third source. \method{} and SRP-DNN count about $41$--$42\%$ of three-source scenes correctly and count most of the rest as two. \method{} has the highest detection precision and F1 ($0.97$ and $0.91$), i.e., its peaks are rarely spurious, while its counting accuracy on one- and two-source scenes ($93.5\%$) is slightly below that of SRP-DNN ($95.6\%$). The third source in a reverberant mixture produces a weaker peak than the training data taught the models to expect, and training with $K{=}3$ would be the direct remedy.

\subsection{Coherence-Gated Frequency Weighting}
\label{sec:fw}

\begin{table}[pos=htbp]
\centering
\small
\caption{Coherence-gated frequency weighting (GKNO-FW) against GKNO and IPDnet.}
\label{tab:fw}
\begin{adjustbox}{max width=\textwidth}
\begin{tabular}{lcccccccc}
\toprule
\rowcolor{oursbg}& Params & MAE & MAE$_{Q=360}$ & $K{=}2$ & SNR 10--15\,dB & $T_{60}$ 0.6--0.7\,s & OOD & Glasses \\
\midrule
IPDnet  & 0.77M & \textbf{2.81} & \underline{2.80} & \textbf{3.31} & \textbf{3.75} & \textbf{3.20} & \textbf{3.33} & 5.12 \\
\rowcolor{oursbg}GKNO    & 0.91M & 2.97 & \textbf{2.78} & 3.68 & 4.87 & \underline{4.01} & \underline{3.42} & \textbf{4.36} \\
GKNO-FW & 0.97M & \underline{2.96} & \underline{2.80} & \underline{3.59} & \underline{4.81} & 4.20 & 3.47 & \underline{4.46} \\
\bottomrule
\end{tabular}
\end{adjustbox}
\end{table}

\method{} is least accurate at low SNR and in strong reverberation (Section~\ref{sec:conditions}), which Section~\ref{sec:discussion} attributes to the uniform frequency weighting of the PHAT. Table~\ref{tab:fw} tests this diagnosis with the coherence gate of Eq.~\eqref{eq:fgate}, trained exactly like \method{}. The gate does not help. GKNO-FW and \method{} are indistinguishable overall: the MAE differs by $-0.01^\circ$ (95\% interval $[-0.24, +0.22]$) in-distribution, by $+0.02^\circ$ at $Q{=}360$, and by $+0.09^\circ$ ($[-0.00, +0.18]$) on the unseen arrays (a paired difference that weights scenes equally; the source-weighted OOD values in Table~\ref{tab:fw} differ by $+0.05^\circ$), and GKNO-FW has the lower error in only $47$--$49\%$ of the scenes. In the conditions the gate was designed for, the change is within noise: $4.87\to4.81^\circ$ at $10$--$15$\,dB SNR, and $4.01\to4.20^\circ$ for $T_{60}{=}0.6$--$0.7$\,s. IPDnet ($3.75^\circ$ and $3.20^\circ$) remains clearly better there.

The diagnosis therefore needs revising. The lift $\psi$ already sees the whole aligned spectrum of a pair and can learn to discount incoherent bins, so an explicit coherence gate adds no information. What neither model can see is the \emph{magnitude} of the spectra, which the PHAT normalizes away: a bin dominated by noise and a bin dominated by the direct path look alike after normalization if their phases happen to agree. Recovering this information, for example with magnitude- or SNR-weighted cross-spectra as input features, is a more promising remedy than re-weighting the PHAT. We keep \method{} without the gate as the main model.

\subsection{Sensitivity to Hyper-Parameters}
\label{sec:sensitivity}

\begin{table}[pos=htbp]
\centering
\small
\caption{Sensitivity to the target width $\sigma$, the Fourier modes $N$, and the FNO width $W$ (one seed).}
\label{tab:sens}
\begin{tabular}{llcccccc}
\toprule
\rowcolor{oursbg}& Setting & Params & MAE & MAE$_{Q=360}$ & $K{=}2$ & OOD & Glasses \\
\midrule
\rowcolor{oursbg}Default & $\sigma{=}4^\circ$, $N{=}24$, $W{=}64$ & 0.91M & 3.01 & \textbf{2.75} & 3.74 & \textbf{3.31} & 4.14 \\
\midrule
\multirow{3}{*}{Target}
 & $\sigma{=}2^\circ$ & 0.91M & \underline{2.92} & \underline{2.76} & 3.61 & \textbf{3.31} & 4.15 \\
 & $\sigma{=}6^\circ$ & 0.91M & 3.16 & 3.02 & 4.00 & 3.41 & 4.92 \\
 & $\sigma{=}8^\circ$ & 0.91M & 3.14 & 2.77 & 3.95 & 3.61 & 4.78 \\
\midrule
\multirow{2}{*}{Modes}
 & $N{=}12$ & 0.61M & 3.03 & 2.88 & 3.72 & 3.45 & 4.90 \\
 & $N{=}48$ & 1.50M & \underline{2.92} & \underline{2.76} & \underline{3.54} & 3.70 & 4.96 \\
\midrule
\multirow{2}{*}{Width}
 & $W{=}32$  & 0.45M & 3.07 & 2.90 & 3.84 & \underline{3.33} & \underline{4.04} \\
 & $W{=}128$ & 2.73M & \textbf{2.84} & 2.85 & \textbf{3.48} & 3.40 & \textbf{3.92} \\
\bottomrule
\end{tabular}
\end{table}
\begin{table}[pos=htbp]
\centering
\small
\caption{Target width $\sigma{=}2^\circ$ against the default $4^\circ$. Bottom: paired difference ($2^\circ-4^\circ$).}
\label{tab:sig2}
\begin{tabular}{lccccc}
\toprule
\rowcolor{oursbg}& MAE & MAE$_{Q=360}$ & Median & $K{=}2$ & OOD \\
\midrule
\rowcolor{oursbg}$\sigma{=}4^\circ$ & $2.97{\pm}0.08$ & $\mathbf{2.78}{\pm}0.03$ & $1.15{\pm}0.03$ & $3.68{\pm}0.12$ & $3.42{\pm}0.13$ \\
$\sigma{=}2^\circ$ & $\mathbf{2.94}{\pm}0.06$ & $2.86{\pm}0.10$ & $\mathbf{1.04}{\pm}0.01$ & $\mathbf{3.61}{\pm}0.16$ & $\mathbf{3.33}{\pm}0.13$ \\
\midrule
$\Delta$ ID, $Q{=}72$  & \multicolumn{5}{l}{$-0.02$ [$-0.21$, $+0.16$], better in 58\% of scenes} \\
$\Delta$ ID, $Q{=}360$ & \multicolumn{5}{l}{$+0.07$ [$-0.09$, $+0.23$], better in 52\%} \\
$\Delta$ OOD, $Q{=}72$ & \multicolumn{5}{l}{$-0.09$ [$-0.17$, $+0.00$], better in 59\%} \\
$\Delta$ OOD, $Q{=}360$ & \multicolumn{5}{l}{$-0.04$ [$-0.13$, $+0.05$], better in 53\%} \\
\bottomrule
\end{tabular}
\end{table}

We vary one hyper-parameter of \method{} at a time around the default: the target width $\sigma\in\{2,4,6,8\}^\circ$ (with the same $Q_{\mathrm{tr}}=120$ grid and $8^\circ$ decoder), the number of Fourier modes $N\in\{12,24,48\}$, and the FNO width $W\in\{32,64,128\}$. These runs use one seed (seed 0), except that $\sigma{=}2^\circ$ was repeated with three seeds; the seed-to-seed standard deviation of the default model is $0.08^\circ$ in-distribution and $0.13^\circ$ out of distribution. Table~\ref{tab:sens} shows that \method{} is not sensitive to these choices: across all seven settings the in-distribution MAE stays within $2.84$--$3.16^\circ$, at most two seed standard deviations from the default ($3.01^\circ$), so the reported results are not the product of fine tuning. Three trends are nevertheless consistent across metrics.

With one seed, differences below about $0.15^\circ$ (two seed standard deviations of the default model) are not conclusive.

\paragraph{Target width.}
Narrower is better: $\sigma{=}6^\circ$ and $8^\circ$ are worse than $4^\circ$ for two-source scenes ($K{=}2$: $4.00^\circ$ and $3.95^\circ$ against $3.74^\circ$) and on the unseen arrays, consistent with the merged peaks of wide targets (Section~\ref{sec:training}). Even $\sigma{=}2^\circ$, narrower than the $3^\circ$ training grid, trains stably. Because it looked better with one seed, we trained two more seeds (Table~\ref{tab:sig2}). Over three seeds $\sigma{=}2^\circ$ ties with $4^\circ$ in mean error (ID $2.94^\circ$ against $2.97^\circ$, $Q{=}360$ $2.86^\circ$ against $2.78^\circ$, pooled OOD $3.33^\circ$ against $3.42^\circ$; every paired 95\% interval contains zero). Its median error is clearly lower ($1.04^\circ$ against $1.15^\circ$), and it wins in $58\%$ of the scenes. A narrower target thus makes peaks that are already correct more precise, but it does not reduce the gross errors that dominate the MAE. We keep $\sigma{=}4^\circ$ as the default.

\paragraph{Capacity of the Fourier layers.}
Twelve modes cost little in-distribution but more on unseen arrays (OOD $3.45^\circ$, Glasses $4.90^\circ$). Forty-eight modes fit the training family slightly better ($2.92^\circ$) but generalize worse (OOD $3.70^\circ$, Rand-3 $10.2^\circ$), as high angular frequencies let the field encode structure specific to the training arrays. Twenty-four modes is the best compromise. Halving the FNO width ($W{=}32$, 0.45M parameters) costs only $0.06^\circ$ and leaves the unseen-array error unchanged ($3.33^\circ$), so a model of half the size is a practical option. Doubling it ($W{=}128$, 2.73M) gives the lowest in-distribution error of all settings ($2.84^\circ$) and the best Glasses error ($3.92^\circ$), but not a better OOD mean, at three times the parameters.

\subsection{Simulated Copies of the Real Layouts}
\label{app:reallayouts}
To separate the layout from the recordings, we simulated four of the RealMAN sub-arrays with the simulator and settings of the in-distribution test set, using the official coordinates (Table~\ref{tab:reallayouts}). With the centre microphone, \method{} has the lowest MAE of the three methods ($2.61^\circ$), and adding the centre microphone lowers its error ($3.26\to2.61^\circ$). On the irregular layout the three methods are within $0.25^\circ$ of each other. Injecting the timing offsets observed in the real recordings into the simulated copy raises the error of \method{} only from $2.61^\circ$ to $2.96^\circ$.

\begin{table}[pos=htbp]
\centering
\small
\caption{Simulated copies of four RealMAN sub-arrays ($Q{=}360$).}
\label{tab:reallayouts}
\setlength{\tabcolsep}{4pt}
\begin{adjustbox}{max width=\textwidth}
\begin{tabular}{lcc>{\columncolor{oursbg}}cccc}
\toprule
\rowcolor{oursbg}Layout & IPDnet & SRP-DNN & GKNO & $\Delta$ vs.\ IPDnet & $\Delta$ vs.\ SRP-DNN & GKNO, real \\
\midrule
Circular, 4 mics, 3\,cm & \textbf{2.87}$\pm$0.03 (\underline{1.66}) & 3.64$\pm$0.18 (1.87) & \underline{3.26}$\pm$0.02 (\textbf{1.26}) & $+0.28$ [$+0.05$, $+0.52$] & $-0.16$ [$-0.43$, $+0.11$] & 8.95 \\
Circular, 8 mics, 9\,cm & 1.88$\pm$0.15 (0.73) & \textbf{0.98}$\pm$0.03 (\underline{0.48}) & \underline{1.14}$\pm$0.05 (\textbf{0.42}) & $-0.65$ [$-0.85$, $-0.46$] & $+0.13$ [$-0.02$, $+0.27$] & 8.42 \\
\midrule
Circular, 4 mics, 3\,cm + centre & \underline{2.76}$\pm$0.08 (\underline{1.83}) & 3.96$\pm$0.09 (1.93) & \textbf{2.61}$\pm$0.06 (\textbf{1.19}) & $-0.23$ [$-0.41$, $-0.03$] & $-0.93$ [$-1.19$, $-0.66$] & 17.13 \\
Irregular, 6 mics, 3--9\,cm & 1.89$\pm$0.17 (1.02) & \textbf{1.66}$\pm$0.03 (\underline{0.95}) & \underline{1.75}$\pm$0.04 (\textbf{0.82}) & $-0.14$ [$-0.30$, $+0.02$] & $+0.02$ [$-0.09$, $+0.15$] & 13.08 \\
\bottomrule
\end{tabular}
\end{adjustbox}
\end{table}

\subsection{Paired Differences}
\label{app:realdelta}
Table~\ref{tab:sig} gives the paired comparison of \method{} with IPDnet and SRP-DNN on the in-distribution set and the nine unseen arrays, which is discussed in Section~\ref{sec:results}.

\begin{table}[pos=htbp]
\centering
\small
\caption{Paired MAE difference, GKNO minus baseline, on the simulated test sets ($Q{=}360$). Bold/underlined: interval below/above zero. $^{*}$/$^{\dagger}$: signed-rank test favours GKNO/the baseline.}
\label{tab:sig}
\begin{adjustbox}{max width=\textwidth}
\begin{tabular}{lcc}
\toprule
\rowcolor{oursbg}Test set & vs.\ IPDnet & vs.\ SRP-DNN \\
\midrule
In-distribution & -0.02$^{*}$ [-0.28, +0.25] & -0.26 [-0.57, +0.05] \\
Unseen (pooled) & -0.03$^{*}$ [-0.17, +0.11] & -0.09$^{*}$ [-0.25, +0.06] \\
\midrule
Circ-3 & \underline{+1.22} [+0.78, +1.67] & \underline{+1.48}$^{\dagger}$ [+1.03, +1.94] \\
Circ-5 & \textbf{-0.35}$^{*}$ [-0.57, -0.12] & +0.07 [-0.11, +0.27] \\
Circ-8 & \textbf{-0.61}$^{*}$ [-0.80, -0.41] & \textbf{-0.26} [-0.39, -0.12] \\
Rand-3 & \underline{+3.07}$^{\dagger}$ [+2.39, +3.79] & \underline{+0.89} [+0.02, +1.77] \\
Rand-5 & \textbf{-0.31}$^{*}$ [-0.58, -0.03] & \textbf{-1.05}$^{*}$ [-1.44, -0.67] \\
Rand-8 & \textbf{-0.55}$^{*}$ [-0.82, -0.26] & \textbf{-0.66}$^{*}$ [-0.97, -0.33] \\
Glasses & \textbf{-0.90}$^{*}$ [-1.49, -0.28] & \textbf{-1.49}$^{*}$ [-2.27, -0.75] \\
Hex-7 & \textbf{-0.91}$^{*}$ [-1.10, -0.72] & -0.10$^{*}$ [-0.24, +0.04] \\
CircL-6 & \textbf{-0.95}$^{*}$ [-1.37, -0.54] & +0.29 [-0.02, +0.60] \\
\bottomrule
\end{tabular}
\end{adjustbox}
\end{table}

Table~\ref{tab:realdelta} gives the paired differences in MAE between \method{} and IPDnet (and, for the two-talker mixtures, SRP-DNN) on the real recordings of Tables~\ref{tab:real} and~\ref{tab:real2}, with 95\% bootstrap intervals over the windows. Negative values favour \method{}. Table~\ref{tab:diffusedelta} gives the corresponding differences for the comparison of white and diffuse noise in Table~\ref{tab:diffuse}.

\begin{table*}[pos=htbp]
\centering
\small
\caption{Paired MAE difference, \method{} minus baseline, on the real recordings ($Q{=}360$).}
\label{tab:realdelta}
\setlength{\tabcolsep}{4pt}
\begin{adjustbox}{max width=\textwidth}
\begin{tabular}{lccccccc}
\toprule
\rowcolor{oursbg}Baseline & 4 mics, 3\,cm & 8 mics, 3\,cm & 4 mics, 6\,cm & 8 mics, 6\,cm & 8 mics, 9\,cm & 4 mics, 3\,cm + centre & Irregular, 6 mics \\
\midrule
\multicolumn{8}{l}{\emph{One talker}} \\
vs.\ IPDnet & $-2.65$ [$-3.39$, $-1.91$] & $-3.11$ [$-3.86$, $-2.37$] & $-0.94$ [$-1.60$, $-0.28$] & $-0.99$ [$-1.73$, $-0.26$] & $-0.95$ [$-1.70$, $-0.18$] & $+4.87$ [$+3.98$, $+5.76$] & $+2.35$ [$+1.57$, $+3.12$] \\
\midrule
\multicolumn{8}{l}{\emph{Two talkers}} \\
vs.\ IPDnet & $-1.10$ [$-1.71$, $-0.49$] & $-1.91$ [$-2.46$, $-1.36$] & $-0.91$ [$-1.45$, $-0.38$] & $-1.87$ [$-2.46$, $-1.28$] & $-1.19$ [$-1.72$, $-0.67$] & $+3.44$ [$+2.64$, $+4.24$] & $+0.93$ [$+0.28$, $+1.58$] \\
vs.\ SRP-DNN & $-3.31$ [$-3.97$, $-2.64$] & $-3.81$ [$-4.46$, $-3.15$] & $+0.33$ [$-0.22$, $+0.89$] & $-0.48$ [$-1.05$, $+0.10$] & $+0.12$ [$-0.38$, $+0.63$] & $+0.63$ [$-0.22$, $+1.49$] & $+2.15$ [$+1.46$, $+2.84$] \\
\bottomrule
\end{tabular}
\end{adjustbox}
\end{table*}

\begin{table}[pos=htbp]
\centering
\small
\caption{Paired MAE differences for Table~\ref{tab:diffuse} ($Q{=}360$). Top: \method{} minus baseline. Bottom: diffuse minus white.}
\label{tab:diffusedelta}
\setlength{\tabcolsep}{4pt}
\begin{adjustbox}{max width=\textwidth}
\begin{tabular}{lcccc}
\toprule
 & \multicolumn{2}{c}{SNR $10$--$30$\,dB} & \multicolumn{2}{c}{SNR $0$--$10$\,dB} \\
 \cmidrule(lr){2-3}\cmidrule(lr){4-5}
\rowcolor{oursbg} & White & Diffuse & White & Diffuse \\
\midrule
vs.\ IPDnet & $-0.29$ [$-0.54$, $-0.04$] & $+0.10$ [$-0.18$, $+0.39$] & $+0.76$ [$+0.14$, $+1.38$] & $+2.43$ [$+1.75$, $+3.12$] \\
vs.\ SRP-DNN & $-0.28$ [$-0.55$, $+0.00$] & $+0.03$ [$-0.27$, $+0.34$] & $+3.21$ [$+2.69$, $+3.74$] & $+4.09$ [$+3.47$, $+4.71$] \\
\midrule
IPDnet & \multicolumn{2}{c}{$+0.10$ [$-0.08$, $+0.28$]} & \multicolumn{2}{c}{$+0.22$ [$-0.34$, $+0.78$]} \\
SRP-DNN & \multicolumn{2}{c}{$+0.19$ [$+0.08$, $+0.30$]} & \multicolumn{2}{c}{$+1.01$ [$+0.68$, $+1.36$]} \\
GKNO (ours) & \multicolumn{2}{c}{$+0.49$ [$+0.27$, $+0.73$]} & \multicolumn{2}{c}{$+1.89$ [$+1.27$, $+2.52$]} \\
\bottomrule
\end{tabular}
\end{adjustbox}
\end{table}

\section{Experimental Settings and Hyperparameters}
\label{app:experimental_details}

This appendix gives the full experimental setup: the data, arrays, baselines, evaluation protocol, and statistical tests, followed by the training configuration shared by the learned models and the two exceptions made for individual baselines.

\subsection{Data, Baselines, and Evaluation Protocol}
\label{app:setup}

\paragraph{Data.}

Scenes are simulated with the image method~\citep{allen1979image} in
pyroomacoustics~\citep{scheibler2018pyroomacoustics}. Rooms measure
$4$--$9\times3$--$7\times2.5$--$3.5$\,m, with reverberation time $T_{60}\in[0.2,0.7]$\,s
(inverse Sabine, maximum reflection order 14). The array centre is at least 1\,m
from the walls, at a height of $0.8$--$1.5$\,m.
Sources are placed $1$--$3$\,m from the array centre, at a height of
$1.2$--$1.9$\,m, at least $20^\circ$ apart in azimuth, with a random gain of
$\pm3$\,dB. Signals are 1\,s segments of mostly active speech from
LibriSpeech~\citep{panayotov2015librispeech}: dev-clean speakers for training, and the test-clean speakers split into two disjoint halves
for validation and test. White noise is added at an
SNR of $10$--$30$\,dB, and half of the scenes contain $K=2$ sources.
The STFT uses a 512-point Hann window with hop 256 at 16\,kHz, keeping bins
$1$--$256$, so $T=61$ frames.

\paragraph{Arrays.}
Training uses two array families, each with 4 or 6 microphones and a random rotation: circular arrays with a radius of $3$--$6$\,cm, and random arrays drawn from a Poisson-disk layout within a radius of $3$--$7$\,cm with a minimum spacing of $1.5$\,cm. The in-distribution test set follows the training distribution. Nine further test sets use layouts never seen in training: circular arrays with 3, 5, and 8 microphones (Circ-3, Circ-5, Circ-8); random arrays with 3, 5, and 8 microphones (Rand-3, Rand-5, Rand-8); a glasses-frame layout with two rows of 2 or 3 microphones ($12$--$16\times3$--$5$\,cm, with 3\,mm jitter; Glasses); a 7-microphone hexagonal array with a centre microphone (radius $4$--$6$\,cm; Hex-7); and a large 6-microphone circle (radius $9$--$11$\,cm; CircL-6). There are 40{,}000 training scenes, 2{,}000 validation scenes, and 1{,}500 scenes per test set.

\paragraph{Baselines.}
We compare against eight learned methods. IPDnet~\citep{wang2024ipdnet} and SRP-DNN~\citep{yang2022srpdnn} regress pairwise phase differences, and Neural-SRP~\citep{grinstein2024neuralsrp} learns the steered response. Cross3D~\citep{diazguerra2021cross3d} and IcoDOA~\citep{diazguerra2023icodoa} are CNNs on SRP maps, for which we use the official networks with the output layer adapted to static sources. DeepSets~\citep{zaheer2017deepsets}, Set Transformer~\citep{lee2019settransformer}, and DeepONet~\citep{lu2021deeponet} are set and operator networks over microphone pairs. Each pair is a token formed by its frame-averaged PHAT cross-spectrum and three geometric features of its baseline $\bm d_p$. DeepSets encodes the tokens with an MLP and pools them by mean and max, and the Set Transformer uses three self-attention layers and mean pooling; both map the pooled vector to logits on the 72-point grid. DeepONet uses the DeepSets encoder as branch and an MLP on Fourier features of $\theta$ as trunk, so it can be queried at any $\theta$. We also compare against six classical methods: SRP-PHAT~\citep{dibiase2000srp}, MUSIC~\citep{schmidt1986music}, NormMUSIC~\citep{salvati2014incoherent}, TOPS~\citep{yoon2006tops}, CSSM~\citep{wang1985cssm}, and WAVES~\citep{diclaudio2001waves}. For these, the frequency band is selected on validation data.

\paragraph{Training protocol and evaluation.}
All learned models are trained for 20 epochs with AdamW~\citep{loshchilov2019adamw} (weight decay $10^{-4}$), 500 warm-up steps, a cosine schedule planned over 100 epochs, bf16 mixed precision, and the same geometry augmentation. Training is stopped after 20 epochs for every model, so that all models receive the same budget; at that point the learning rate is still about $90\%$ of its peak value. Every model is trained with three seeds, and the checkpoint is selected on validation MAE only. Each update uses a batch of 4 scenes and a learning rate of $10^{-3}$, with two exceptions in which a baseline is trained at the setting that is better for it: Cross3D and IcoDOA use a learning rate of $10^{-4}$, and Neural-SRP, DeepSets, Set Transformer, and DeepONet use an effective batch of 128 (Appendix~\ref{app:training_protocols}). Estimates are matched to the ground truth by the best permutation. We report the mean absolute azimuth error (MAE, degrees) over all sources and separately for $K=1$ and $K=2$, together with the median error and the accuracy within $10^\circ$ (Acc@10$^\circ$). Unless stated otherwise, the field is evaluated on $Q=72$ directions ($5^\circ$ spacing), the grid on which the fixed-grid baselines are defined. The paired tests, the evaluations outside the training conditions (Section~\ref{sec:b123}), and the real recordings (Section~\ref{sec:real}) use $Q=360$. Robustness is measured on the in-distribution test set under two perturbations, identical for every method: Gaussian errors added to the microphone coordinates given to the model, and one randomly removed microphone. Results are reported as mean $\pm$ standard deviation across seeds. In all tables, the row or column of \method{} is shaded.

\paragraph{Statistical testing.}
To compare two methods we use their predictions on identical scenes, with each method's per-scene error averaged over its three seeds. We report the difference in MAE with a 95\% interval from 10{,}000 scene-bootstrap resamples, the fraction of scenes in which one method has the lower error, and a two-sided Wilcoxon signed-rank test on the per-scene differences, Holm-corrected over all comparisons of a table; the direction of a significant result is that of the larger rank sum. The views are complementary: the MAE is sensitive to rare gross errors, the win rate counts scenes regardless of the size of the difference, and the signed-rank test lies between the two. They can therefore disagree on the same test set, and we report a method as significantly more accurate in MAE only when the bootstrap interval excludes zero. Two weightings are in use. In Table~\ref{tab:sig} and in Section~\ref{sec:results}, the difference in MAE is the difference of the two reported MAEs, which weight every source equally, and each bootstrap resample draws whole scenes and recomputes this difference, so the estimate and its interval refer to the same quantity. The win rate and the signed-rank test use the mean error of each scene and therefore weight every scene equally. The paired differences of the supplementary test sets (Tables~\ref{tab:diffusedelta} and~\ref{tab:reallayouts}) are also means of per-scene differences, so on sets that mix one- and two-source scenes they are not exactly the difference of the two reported MAEs. On the real recordings every scene has the same number of sources, and the two weightings coincide.

\subsection{Training Configurations}
\label{app:training_protocols}

Table~\ref{tab:training-config} summarizes the training configuration. All learned models share it, so that differences in accuracy reflect the models and not their training budgets.

\begin{table}[pos=htbp]
\centering
\small
\setlength{\tabcolsep}{8pt}
\caption{Training configuration of the learned models.}
\label{tab:training-config}
\begin{tabular}{@{}ll@{}}
\toprule
\rowcolor{oursbg}Configuration & Setting \\
\midrule
Optimizer & AdamW, weight decay $10^{-4}$ \\
Learning rate & $10^{-3}$ ($10^{-4}$ for Cross3D and IcoDOA) \\
LR scheduler & 500 warm-up steps, cosine schedule planned over 100 epochs \\
Epochs & 20 \\
Batch size & 4 scenes (128 for Neural-SRP, DeepSets, Set Transformer, and DeepONet) \\
Precision & bf16 mixed precision \\
Augmentation & Geometry augmentation of Section~\ref{sec:training} \\
Training data & 40{,}000 scenes (validation: 2{,}000 scenes) \\
Seeds & 3 \\
Checkpoint selection & Validation MAE \\
\bottomrule
\end{tabular}
\end{table}

\paragraph{Learning rate.}
Cross3D and IcoDOA use a learning rate of $10^{-4}$, as in their official recipes, because they diverge at $10^{-3}$. All other models use $10^{-3}$.

\paragraph{Batch size.}
Neural-SRP, DeepSets, Set Transformer, and DeepONet use an effective batch of 128 (16 scenes $\times$ 8 accumulation steps). We also trained them at batch 4, with three seeds each and the same schedule. This was worse for all four: the best validation MAE over seeds rose from $8.2^\circ$ to $31.6^\circ$ for Neural-SRP, from $9.7^\circ$ to $12.1^\circ$ for DeepSets, from $11.6^\circ$ to $13.2^\circ$ for Set Transformer, and from $10.6^\circ$ to $51.6^\circ$ for DeepONet. One Neural-SRP seed and two DeepONet seeds never left the chance level of about $75^\circ$. We therefore report each of these four methods at batch 128, its better setting.

\end{document}